\documentclass[conference]{IEEEtran}
\usepackage{times}
\usepackage{microtype}
\usepackage[numbers,sort&compress]{natbib}
\usepackage{amsmath,amssymb,graphicx,booktabs,array,multirow}
\usepackage[table]{xcolor}
\usepackage{capt-of,balance,float}
\usepackage[bookmarks=true,hidelinks]{hyperref}
\usepackage{listings}

\lstdefinestyle{plannerjson}{
    basicstyle=\small\ttfamily,
    backgroundcolor=\color{gray!7},
    frame=single,
    rulecolor=\color{gray!25},
    framerule=0.3pt,
    framesep=6pt,
    xleftmargin=6pt,
    xrightmargin=6pt,
    aboveskip=8pt,
    belowskip=8pt,
    columns=fullflexible,
    keepspaces=true,
    showstringspaces=false,
    breaklines=true,
    numbers=none
}
\graphicspath{{figures/}}
\newcommand{\piz}{\ensuremath{\pi_{0.5}}}

\newcommand{\ind}{\mathbf{1}}
\hypersetup{pdftitle={BO-VLA: Behavior Routing and Object Grounding for Compositional Generalization in Vision-Language-Action Models},pdfauthor={},pdfsubject={RSS 2027 manuscript}}

\newif\ifincludeappendix
\includeappendixtrue
\newcommand{\appref}[2]{\ifincludeappendix\ref{#1}\else#2\fi}

\begin{document}
\title{BO-VLA: Behavior Routing and Object Grounding for Compositional Generalization in Vision-Language-Action Models}
\author{
    \IEEEauthorblockN{
    Lingxiang Fan\textsuperscript{1,2,*},
    Yi Wang\textsuperscript{2,3,*},
    Yuying Tian\textsuperscript{1,2},
    Siyuan Feng\textsuperscript{2},
    Mengkai Shi\textsuperscript{2},
    Yunhao Liu\textsuperscript{1} and
    Shuo Feng\textsuperscript{1,4,5,\ensuremath{\dagger}}\\[0.3em]
}
    \IEEEauthorblockA{
        \textsuperscript{1}Department of Automation, Tsinghua University \quad
        \textsuperscript{2}DenseAI\\
        \textsuperscript{3}Shanghai Innovation Institute\\
        \textsuperscript{4}Beijing Key Laboratory of Embodied Intelligence Systems\\
        \textsuperscript{5}Institute for Embodied Intelligence and Robotics, Tsinghua University\\
        \textsuperscript{*}Equal contribution.\quad
\textsuperscript{\ensuremath{\dagger}}Corresponding author: Shuo Feng.\\
        Email: \texttt{fshuo@tsinghua.edu.cn}
    }
}
\maketitle
\begin{abstract}
Robotic manipulation is inherently compositional, where reusable behaviors are instantiated across diverse objects and spatial relations. A central challenge for vision-language-action (VLA) models is to learn behavioral knowledge that transfers beyond observed behavior--object combinations while retaining the spatial specificity required for execution. To address this challenge, we present BO-VLA, a behavior-centric framework that jointly learns to share behavior parameters and ground execution in the scene. Behavior-guided expert composition uses behavior-pattern prompts and visual--language context to select and combine low-rank experts, with contrastive router supervision promoting parameter sharing across related interactions. Object-Grounded FiLM (OG-FiLM) uses grounded object locations to modulate action queries, shaping both policy learning and execution. A memory-aware coordinator synchronizes behavioral and spatial conditions across multistage tasks. Compared with state-of-the-art methods, BO-VLA achieves 66.22\% success on LIBERO-Skill and 63.18\% on MESA, exceeding SkillNet and \piz{} by 15.11 and 11.18 percentage points, and reaches 98.55\% on LIBERO-40. In real world multistage compositions tasks, BO-VLA achieves 60.00\% success on a dual-arm robot, outperforming \piz{} by 50.56 percentage points under identical subtask guidance. These results demonstrate that jointly learning reusable behavior parameters and object-grounded execution improves compositional generalization in robotic manipulation.
\end{abstract}

\begin{figure*}[!t]
\centering
\includegraphics[width=.85\textwidth]{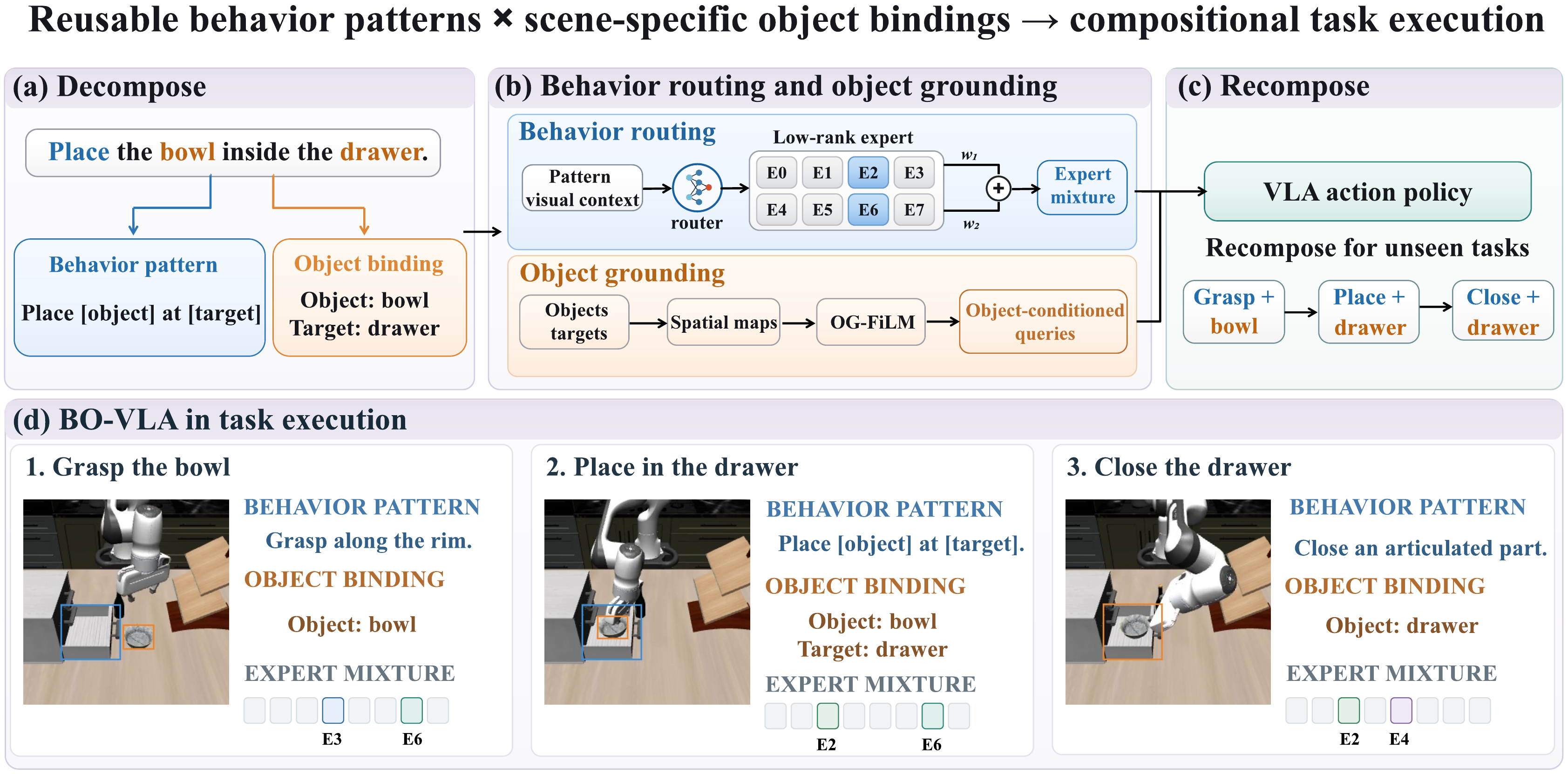}
\caption{\textbf{Behavior--object decomposition and recomposition in BO-VLA.} (a) A subtask separates into a reusable behavior pattern and object-role bindings. (b) Behavior routing and object grounding jointly condition the action policy. (c) Shared behaviors combine with scene-specific bindings for task recomposition. (d) A rollout illustrates concrete pattern descriptions, object bindings, and selected expert mixtures.}
\label{fig:teaser}
\end{figure*}

\begingroup\setlength{\parskip}{2pt plus 2pt}
\section{Introduction}
\label{sec:intro}

Generalizing robotic manipulation beyond seen demonstrations requires policies that reuse familiar behaviors while adapting execution to new objects, spatial layouts, and task sequences~\citep{lakebaroni,skillnet,mesa}. Vision-language-action (VLA) models provide a strong foundation by unifying perception, language, and control~\citep{pi05}, yet they typically mix behavioral semantics and spatial execution within a single network. Manipulation, however, exhibits an inherent compositional structure: picking up a mug, bowl, or bottle shares one interaction objective while demanding different contact strategies and trajectories. This structure motivates sharing behavioral knowledge across tasks while grounding execution in the current scene.

Prior approaches have advanced behavioral reuse and spatial conditioning. Skill-based routing methods focus on sharing parameters across related interactions~\citep{skillnet,smodp}, while spatial-grounding policies focus on conditioning actions on task-relevant locations~\citep{pointvla,openvlaoft}. However, demonstrations couple behaviors with particular objects and spatial layouts, making it challenging to learn behavioral knowledge that transfers to new behavior--object combinations while preserving the spatial specificity required for execution.

BO-VLA addresses this challenge through a unified framework for behavior-guided parameter sharing and object-grounded action learning (Fig.~\ref{fig:teaser}). Through \emph{behavior-guided expert composition}, contrastive supervision aligns routing preferences across related behavior patterns, while visual--language context adapts low-rank expert mixtures to each instance. Through \emph{Object-Grounded FiLM (OG-FiLM)}~\citep{film}, grounded object locations modulate action queries inside the decoder, shaping policy learning jointly with routed experts rather than acting solely at inference. Across multistage tasks, a memory-aware coordinator tracks visual feedback and execution memory within a supplied plan so behavior routing and object grounding evolve together instead of relying on static prompts.

Our main contributions are threefold.
\begin{itemize}
\setlength{\itemsep}{4pt plus 1pt}
\item \textbf{A compositional framework for robotic manipulation.} We propose BO-VLA, a behavior-centric VLA framework that decomposes manipulation into reusable behavior patterns and scene-specific object grounding, enabling learned behaviors to be recomposed across objects and task sequences.
\item \textbf{Behavior-guided expert composition and object-grounded action learning.} We introduce contrastively supervised expert routing to promote parameter sharing across related interactions and OG-FiLM to incorporate grounded object locations into action generation. A memory-aware coordinator synchronizes both mechanisms as tasks progress.
\item \interlinepenalty=10000 \textbf{Extensive evaluation in simulation and the real world.} BO-VLA achieves state-of-the-art performance on LIBERO-Skill and MESA and strong in-domain performance on LIBERO-40~\citep{skillnet,mesa,libero}. Through systematic ablations, we show that behavioral supervision drives generalization, aligned spatial grounding strengthens policy learning itself, and combining both yields complementary gains. Real-world experiments further demonstrate the ability to recompose familiar behaviors into unseen multistage tasks, with BO-VLA outperforming the subtask-conditioned \piz{} baseline across the task compositions in Table~\ref{tab:robot}.
\end{itemize}
\endgroup

\section{Related Work}
\label{sec:related}
\subsection{Compositional skill learning and expert policies}
Skill-based policies support compositional learning by structuring parameter sharing across interactions. Neural Task Programming recursively decomposes demonstrations into hierarchical programs, while CompILE learns behavioral segments that can be recomposed for new tasks~\citep{ntp,compile}. Expert policies bring this specialization into a shared network. MoDE routes denoising computation according to the noise level~\citep{mode}, and semantic approaches use interaction descriptions to organize expert selection. SkillNet organizes parameter sharing through motion codes, VerbNet classes, and skill instances~\citep{skillnet}. At the level of language-described segments, SMoDP uses VLM-annotated verb--noun pairs to supervise skill prediction and contrastively align routing~\citep{smodp}. BO-VLA complements behavior-guided parameter sharing with object-conditioned action queries, jointly learning reusable behavior parameters and their spatially grounded execution.

\subsection{Spatial grounding for action generation}
Spatial grounding connects task semantics to locations relevant for control. CLIPort integrates semantic and spatial representations for language-conditioned manipulation~\citep{cliport}. Explicit geometric interfaces make these locations available to planning and action generation. VoxPoser constructs composable 3D value maps for motion planning~\citep{voxposer}, MOKA uses visual marks to elicit keypoint affordances from VLMs~\citep{moka}, and RoboPoint predicts language-conditioned affordance points~\citep{robopoint}. Within VLA policies, Point-VLA uses bounding-box cues to resolve object references~\citep{pointvla}, while OpenVLA-OFT+ conditions visual features through language-derived FiLM coefficients~\citep{openvlaoft}. BO-VLA connects grounding with feature modulation by using object locations to condition action queries during joint policy learning.

\subsection{Hierarchical planning for manipulation}
Hierarchical methods connect task reasoning to low-level control through different planning interfaces. SayCan combines language-model scores with skill value functions to select skills~\citep{saycan}, whereas HAMSTER supplies coarse 2D end-effector paths to a low-level controller~\citep{hamster}. Execution feedback further supports adaptation as a task progresses. Inner Monologue incorporates success signals and scene descriptions into subsequent decisions~\citep{innermonologue}. BO-VLA uses execution memory to keep behavior routing and object grounding synchronized within a supplied subtask plan.

\begin{figure*}[!t]
\centering
\includegraphics[width=.79\textwidth]{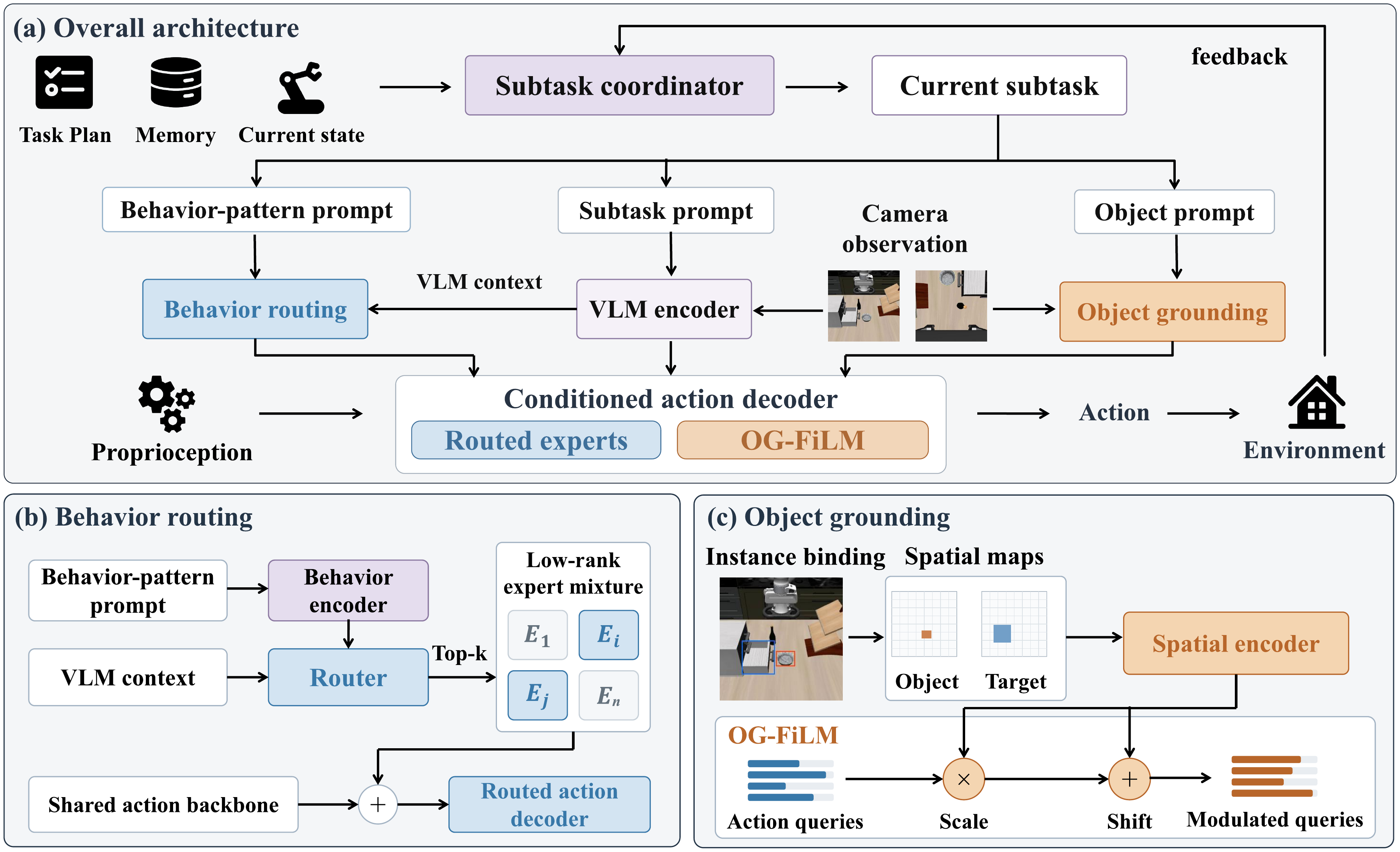}
\caption{\textbf{Behavior routing and object grounding in BO-VLA.} (a) A memory-aware coordinator selects the current subtask within a supplied plan to coordinate behavior routing, VLM encoding, and object grounding. (b) The router combines behavior-pattern embeddings and VLM context to select and weight low-rank experts in the shared action backbone. (c) Instance binding associates object references with detections. Object and Target maps generate scale and shift coefficients that modulate action queries through OG-FiLM.}
\label{fig:architecture}
\end{figure*}

\section{Method}
\label{sec:method}
\subsection{Problem formulation and overview}
We study language-conditioned manipulation with camera observations $o_t$, proprioceptive state $x_t$, and a task instruction $g$. At control step $t$, the policy predicts a chunk $\mathbf A_t=(a_t,\ldots,a_{t+L-1})$ of $L$ robot-control vectors, executes a prefix, and predicts the next chunk from the updated observation. The objective is to generalize to unseen compositions of behaviors, objects, and spatial relations.

BO-VLA represents a subtask as $s_t=\mathcal I(b_t,Z_t)$, where $\mathcal I$ instantiates behavior pattern $b_t$ with objects, targets, relations, and operation parameters $Z_t$ (Fig.~\ref{fig:architecture}a). We abstract the current subtask into a behavior pattern, $b_t=\phi(s_t)$, which provides the semantic condition for expert routing. The VLM encodes complete task--subtask language and images, while grounding produces spatial maps $H_t=\mathcal G(o_t,s_t)$. Routed experts and OG-FiLM condition action generation together with proprioception. Demonstration annotations provide subtasks during training, and the coordinator selects them during execution.

\subsection{Behavior-guided expert composition}
Behavior patterns describe reusable interaction goals and semantic argument roles (Table~\ref{tab:behavior-taxonomy}). Binding these roles specifies a concrete subtask whose contact strategy and trajectory are learned from context and demonstrations. Rather than fixing expert roles, pattern semantics guide a shared expert pool whose specialization emerges during training. Different patterns can share experts, while visual--language context determines their composition for each interaction. This connects cross-task parameter reuse with scene-specific execution. The complete subtask continues to condition the backbone and grounding pathway.

\begin{table*}[!t]
\centering\small
\caption{Representative behavior patterns.}
\label{tab:behavior-taxonomy}
\setlength{\tabcolsep}{4pt}
\begin{tabular}{@{}p{.13\textwidth}p{.42\textwidth}p{.415\textwidth}@{}}
\toprule
Behavior pattern & Pattern description & Intended physical effect\\
\midrule
Pick up & Pick up [object]. & Establish a stable grasp and lift.\\
Place & Place [object] at [target]. & Establish stable support at the target.\\
Pour & Pour [material] from [source] into [receiver]. & Transfer material into a receiving container.\\
Fold & Fold [object] according to [operation]. & Establish a folded configuration.\\
Insert & Insert [object] into [target]. & Establish an insertion relation.\\
Press & Press [part] of [object]. & Apply pressure or actuate a mechanism.\\
Open & Open [object]. & Make an obstructed opening accessible.\\
Close & Close [object]. & Bring an opening to its closed configuration.\\
Rotate & Rotate [object]. & Change object orientation.\\
Align & Align [objects] according to [reference]. & Establish geometric alignment.\\
Stir & Stir [material] in [container]. & Agitate or mix material.\\
Push & Push [object] toward [target]. & Displace an object through pushing contact.\\
$\ldots$ & $\ldots$ & $\ldots$\\
\bottomrule
\end{tabular}
\end{table*}

A frozen encoder embeds the behavior-pattern prompt, and the router combines it with pooled visual and language features from the VLM (Fig.~\ref{fig:architecture}b). It predicts scores $r_t\in\mathbb R^N$ for $N$ experts and selects the $k$ highest-scoring experts as $\mathcal E_t$. A softmax over the selected scores gives mixture weights $p_{t,e}$, with $\sum_{e\in\mathcal E_t}p_{t,e}=1$. Expert $e$ supplies low-rank factors $A_e,B_e$~\citep{lora}, giving
\begin{equation}
 y=W\xi+\sum_{e\in\mathcal E_t}p_{t,e}B_eA_e\xi.
\label{eq:moe}
\end{equation}
Here, $\xi$ and $y$ denote the projection input and output, and $W$ is the trainable shared matrix. One mixture conditions all adapted attention and feed-forward projections at step $t$, while the low-rank factors remain projection-specific. Pattern supervision organizes relative expert preferences across related interactions, and visual--language context adapts their contributions to each scene. The shared decoder therefore supports common control knowledge together with composable expert adaptations. Appendix~\appref{app:router}{A-A} details the expert parameterization.

\subsection{Object grounding with OG-FiLM}
Object grounding binds the entities referenced by the current subtask to the scene as separate confidence-weighted Object and Target maps aligned with the RGB views. A detector proposes candidate boxes, and instance binding resolves subtask references using object descriptions and spatial relations (Fig.~\ref{fig:architecture}c). The resulting maps condition the action decoder, while the visual backbone receives the original images.

OG-FiLM applies bounded, layer-wise modulation to action queries. A spatial encoder $f_\omega$ with learned parameters $\omega$ maps $H_t$ to a residual scale vector $\gamma_t$ and an additive shift vector $\beta_t$:
\begin{equation}
 [\gamma_t,\beta_t]=c\tanh\!\left(f_\omega(H_t)-f_\omega(0)\right).
\label{eq:film}
\end{equation}
The constant $c>0$ bounds the coefficients. The encoder is shared across decoder layers and produces feature-wise vectors applied to every query position. At layer $\ell$, a learned strength $a_\ell\in(0,1)$ controls their effect on each action-query vector $q_{t,\ell}$ after expert composition:
\begin{equation}
 q'_{t,\ell}=q_{t,\ell}\odot(1+a_\ell\gamma_t)+a_\ell\beta_t.
\label{eq:query}
\end{equation}
Subtracting $f_\omega(0)$ makes the transformation the identity for zero spatial input, and a zero-initialized output head preserves the pretrained decoder at the start of training. By changing the queries used to score visual keys, OG-FiLM makes visual feature retrieval depend on the grounded object locations. The action loss updates the spatial encoder and policy together, so aligned object locations shape both policy learning and action generation. Appendices~\appref{app:grounding}{A-B}--\appref{app:ogfilm}{A-C} specify detection, map construction, and initialization.

\subsection{Memory-aware subtask coordination}
The coordinator $\mathcal P$ tracks execution progress within a supplied ordered plan $\mathcal S_g=(s^{(1)},\ldots,s^{(K_g)})$, whose $K_g$ subtasks specify operations and object references. At request $n$, it combines the current images and a bounded causal visual history $\mathcal V_n$ with the supplied stage estimate $z_n^{\rm in}$ and execution memory $m_n^{\rm in}$. Memory records visually supported object states and completed interactions, preserving progress beyond the current view. The coordinator returns an updated stage $\hat z_n\in\{1,\ldots,K_g\}$ and memory $\hat m_n$:
\begin{equation}
 (\hat z_n,\hat m_n)=\mathcal P(g,\mathcal S_g,\mathcal V_n,z_n^{\rm in},m_n^{\rm in}).
\label{eq:planner}
\end{equation}

At control step $t$, the latest accepted stage $z_t$ selects the subtask $s_t=s^{(z_t)}$, updating the behavior-pattern prompt $b_t$ and the object-role bindings used to construct $H_t$. This shared progress estimate keeps behavior selection and object grounding aligned as execution advances. Appendices~\appref{app:coordinator-interface}{C-C}--\appref{app:async}{C-D} specify response acceptance and update timing.

\begin{table*}[!t]
\centering\small
\caption{LIBERO-Skill results (450 episodes).}
\label{tab:skill}
\setlength{\tabcolsep}{7pt}
\begin{tabular}{lrrrrrrr}\toprule
Task & BO-VLA & M-S & M-R & M-K & M-KS & SkillNet & \piz{}\\\midrule
T01: Two cans into basket & 47 & 38 & 41 & 41 & 31 & 36 & 8\\
T02: Open top drawer; bowl onto plate & 50 & 49 & 50 & 49 & 48 & 27 & 37\\
T03: Bowl into bottom drawer; close it & 33 & 29 & 12 & 17 & 19 & 33 & 9\\
T04: Close top drawer; black bowl onto plate & 46 & 43 & 45 & 47 & 47 & 48 & 48\\
T05: Close top drawer; close microwave & 4 & 20 & 5 & 7 & 3 & 14 & 3\\
T06: Stack bowls; open top drawer & 19 & 23 & 22 & 18 & 29 & 23 & 16\\
T07: Black bowl onto plate; close microwave & 48 & 39 & 41 & 39 & 28 & 13 & 33\\
T08: Close drawer; turn off stove & 19 & 4 & 9 & 2 & 5 & 8 & 2\\
T09: Black bowl onto plate; open microwave & 32 & 18 & 18 & 16 & 23 & 28 & 0\\\midrule
Total / 450 & \textbf{298} & 263 & 243 & 236 & 233 & 230 & 156\\
Success (\%) & \textbf{66.22} & 58.44 & 54.00 & 52.44 & 51.78 & 51.11 & 34.67\\\bottomrule
\end{tabular}
\end{table*}

\subsection{Joint optimization}
Training demonstrations provide observations, action targets, subtask descriptions, behavior labels, and object-role references. We jointly optimize the policy backbone, router, expert factors, and spatial modulation parameters. The objective combines action imitation with routing supervision:
\begin{equation}
 \mathcal L=\mathcal L_{\rm act}
 +\lambda_{\rm pat}\mathcal L_{\rm pat}
 +\lambda_{\rm bal}\mathcal L_{\rm bal}.
\label{eq:objective}
\end{equation}
Here, $\mathcal L_{\rm act}$ denotes the action-learning objective of the underlying VLA policy, and $\mathcal L_{\rm pat}$ is the behavior-pattern contrastive loss~\citep{supcon}. The Switch-style loss $\mathcal L_{\rm bal}$~\citep{switch} couples expert-assignment frequencies with mean routing probabilities to distribute learning across the expert pool. Coefficients $\lambda_{\rm pat}$ and $\lambda_{\rm bal}$ control their contributions. Appendices~\appref{app:objectives}{B-B}--\appref{app:optimization}{B-C} specify the objectives and optimization settings.

For training sample $i$, $\bar r_i$ is its pre-selection router score vector after mean centering and $\ell_2$ normalization. Let $\mathcal A_i$ contain eligible comparison samples other than $i$, and let $\mathcal P_i\subseteq\mathcal A_i$ contain those with the same behavior pattern. The remaining comparisons are negatives. With temperature $T>0$ and anchor set $\mathcal B_+$ containing samples with both a positive and a negative, the loss is
\begin{equation}
 \mathcal L_{\rm pat}=
 -\frac{1}{|\mathcal B_+|}\sum_{i\in\mathcal B_+}
 \frac{1}{|\mathcal P_i|}\sum_{j\in\mathcal P_i}
 \log\frac{\exp(\bar r_i^\top\bar r_j/T)}
 {\sum_{u\in\mathcal A_i}\exp(\bar r_i^\top\bar r_u/T)}.
\label{eq:contrast}
\end{equation}
Contrastive supervision shapes relative routing preferences, encouraging parameter sharing without forcing identical expert assignments. Action imitation jointly optimizes the selected experts, their mixture weights, and spatial modulation, connecting semantic behavior structure with the demonstrated control requirements. Appendices~\appref{app:supervision}{B-A}--\appref{app:objectives}{B-B} detail annotation alignment and action-chunk boundary handling.

\section{Experiments}
\label{sec:experiments}
We evaluate unseen task compositions on LIBERO-Skill, generalization across tasks and scenes on MESA, and in-domain multitask execution on LIBERO-40. We further test whether a dual-arm robot can recombine familiar operations into unseen multistage tasks. Component ablations examine the contributions of behavior routing and object grounding, while mechanism studies analyze expert organization, spatially grounded policy learning, and dynamic subtask coordination.

\subsection{Evaluation setup}
\label{sec:setup}
\textbf{Benchmarks and metrics.} LIBERO-Skill~\citep{skillnet} evaluates nine unseen multistage task compositions. MESA~\citep{mesa} covers 140 tasks across in-distribution, spatial, instance, task-composition, and category suites. LIBERO-40~\citep{libero} assesses in-domain execution on 40 tasks across the Spatial, Object, Goal, and LIBERO-10 suites. Each task is evaluated from 50 official initial states under the benchmark's task-completion criteria. We report aggregate episode success on LIBERO-Skill and LIBERO-40 and the equally weighted mean of the five suites for MESA.

\textbf{Training and baselines.} BO-VLA augments pretrained \piz{}~\citep{pi05,openpi} with eight experts and top-2 routing. We jointly fine-tune the backbone and proposed modules using its conditional flow-matching objective~\citep{flowmatching}. On LIBERO-Skill, BO-VLA and its ablations share the demonstration data, sampling scheme, and optimization settings, with 20,000 updates and a global batch size of 32. The detector and behavior encoder remain frozen. We compare with the state-of-the-art VLA baselines \piz{} and SkillNet~\citep{skillnet} on the same official tasks. Dataset-specific training configurations are provided in Appendix~\appref{app:optimization}{B-C}.

\textbf{Parameter overhead.} The eight low-rank expert adapters contain 49.55M parameters in total. Together with the router and OG-FiLM, the added modules introduce 54.98M parameters, equivalent to 12.85\% of the 427.93M-parameter action Transformer in \piz{}. Appendix~\appref{app:parameter-counts}{A-D} gives component counts and their accounting scope.

\textbf{Simulation protocol.} BO-VLA and its ablations share the object detector, instance-binding procedure, and memory-aware VLM coordinator. On LIBERO-Skill, the policy predicts ten-action chunks using ten flow integration steps and executes the first five actions before predicting the next chunk from updated observations. The coordinator is queried every 20 executed actions, and accepted subtask updates take effect at action-block boundaries. Component comparisons use the same initial states, reset procedure, and action budget. Appendix~\appref{app:evaluation}{C} lists dataset-specific execution and coordinator settings.

\subsection{Generalization to unseen task compositions}
\label{sec:skillresults}
\textbf{Overall performance.} BO-VLA achieves 66.22\% success on LIBERO-Skill, surpassing the state-of-the-art SkillNet by 15.11 percentage points and \piz{} by 31.55 points (Table~\ref{tab:skill}). Gains over both baselines span repeated object transfer as well as task sequences combining placement with articulated manipulation, showing benefits across both repeated and heterogeneous interactions.

\begin{figure}[!t]
\centering
\includegraphics[width=.86\columnwidth]{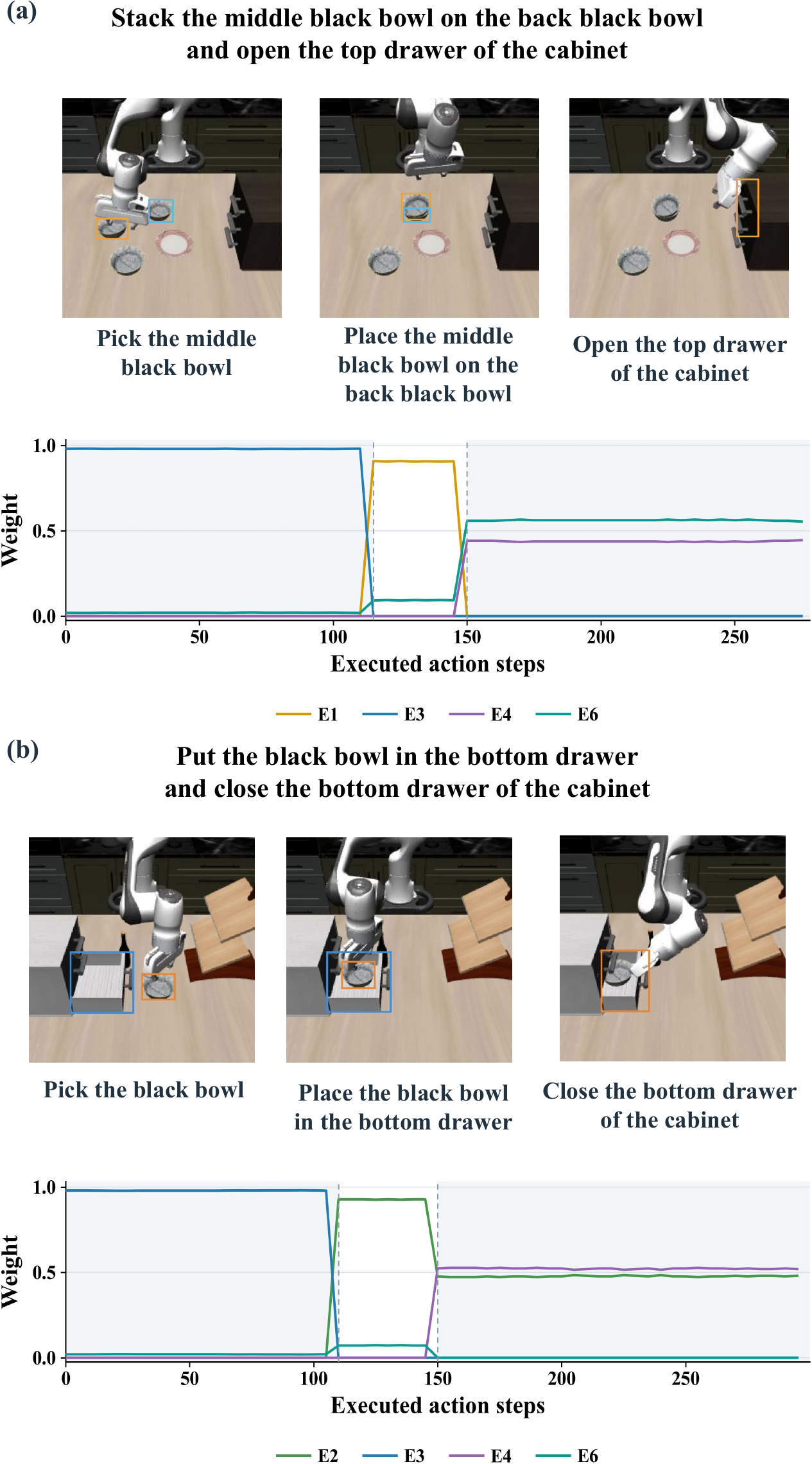}
\caption{\textbf{Expert composition and reuse across subtasks.} Snapshots show successive subtasks. Colored curves show individual expert mixture weights over executed action steps, and dashed lines delimit the corresponding stages. Shared experts form different combinations across subtasks, illustrating behavior-dependent parameter reuse.}
\label{fig:routes}
\end{figure}

\textbf{Comparison design.} Four ablations remove spatial modulation (M-S), the router's behavior-pattern prompt (M-R), routed experts (M-K), or both routed experts and spatial modulation (M-KS). All four retain complete task and subtask inputs to the action backbone. Table~\ref{tab:components} summarizes the configurations, with Subtask denoting backbone subtask text and Pattern denoting the router's behavior prompt. Appendix~\appref{app:variants}{B-D} details the variant and baseline settings.

\begin{table}[!t]
\centering\footnotesize
\caption{Model configurations.}
\label{tab:components}
\setlength{\tabcolsep}{3.8pt}
\begin{tabular}{lcccc}\toprule
Variant & Subtask & Pattern & Experts & Spatial\\\midrule
BO-VLA & Yes & Yes & Yes & Yes\\
M-S & Yes & Yes & Yes & ---\\
M-R & Yes & --- & Yes & Yes\\
M-K & Yes & --- & --- & Yes\\
M-KS & Yes & --- & --- & ---\\
\piz{} & --- & --- & --- & ---\\\bottomrule
\end{tabular}
\end{table}

\textbf{Component contributions.} Removing the behavior-pattern prompt reduces success to 54.00\%, while removing routed experts reduces it to 52.44\%. Both the behavior cue and the expert parameterization therefore contribute to performance. Removing spatial modulation lowers success to 58.44\%. The subtask-conditioned backbone without either module achieves 51.78\%. Adding both mechanisms improves success by 14.44 points, demonstrating the benefit of structured behavior and spatial conditioning.

\begin{figure*}[!t]
\centering
\includegraphics[width=.94\textwidth,trim=0 7bp 0 7bp,clip]{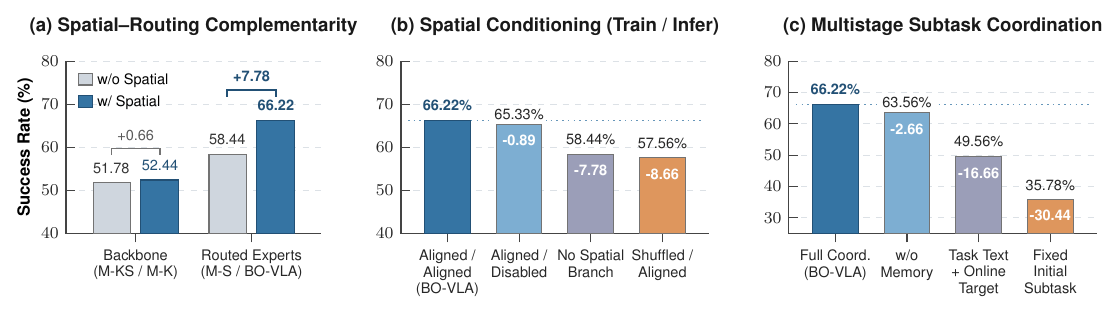}
\caption{\textbf{Mechanism ablations on LIBERO-Skill (450 episodes).} (a) Spatial conditioning yields a much larger gain when paired with routed experts (+7.78 vs.\ +0.66 percentage points), showing complementarity between behavior organization and object grounding. (b) Disabling OG-FiLM only at inference retains 65.33\% success, whereas training without the spatial branch or with shuffled maps drops performance substantially, showing that aligned spatial grounding strengthens policy learning itself. (c) Dynamically updating subtask conditions drives multistage completion, with execution memory providing additional gains over visual history alone.}
\label{fig:ablations}
\end{figure*}

\textbf{Complementary behavior and spatial learning.} Spatial modulation improves success by 7.78 percentage points with routed experts (BO-VLA versus M-S), compared with 0.66 points without them (M-K versus M-KS; Fig.~\ref{fig:ablations}a). This larger gain shows the complementarity of reusable expert adaptations and scene-specific spatial conditioning. Behavior routing organizes shared adaptations, while object grounding supplies the spatial conditions for applying them to the current scene.

\subsection{Behavior organization and grounded policy learning}
\label{sec:mechanisms}
\textbf{Behavioral supervision improves expert organization.} We first examine whether pattern supervision contributes beyond the behavior cue and expert capacity. Removing the direct pattern-contrastive gradient while retaining the behavior prompt, expert architecture, action learning, and load balancing reduces success from 66.22\% to 54.00\%. This 12.22-point gap links semantic routing supervision to improved generalization at fixed expert capacity. This intervention differs from M-R, which removes the behavior-pattern input to the router. Appendix~\appref{app:pattern-ablation}{D-A} specifies the gradient intervention.

Figure~\ref{fig:routes} shows how this organization appears during execution. Expert mixtures change with subtask transitions, while individual experts participate in multiple combinations. Aggregating recorded mixtures across all 450 evaluation episodes by behavior and object (Appendix~\appref{app:routing-analysis}{E}) further confirms that related interactions across different objects recruit overlapping experts while distinct interaction goals yield differentiated mixtures. In contrast, removing the direct contrastive gradient produces less differentiated routing profiles, with many behavior--object groups collapsing onto the same few experts. Together, these analyses connect semantic routing supervision with structured cross-object parameter sharing across the evaluated tasks.

\textbf{Spatial grounding improves policy learning.} Figure~\ref{fig:ablations}b separates spatial conditioning during training from its immediate inference-time effect. Training with OG-FiLM raises success from 58.44\% to 66.22\%, whereas disabling modulation after training retains 65.33\%. The 7.78-point training benefit therefore substantially exceeds the 0.89-point effect of inference-time removal. Shuffling spatial maps across training samples reduces success to 57.56\%, even though evaluation restores the aligned maps. This intervention preserves map values while changing their association with the observed objects and action targets. These comparisons identify aligned spatial information during learning as a major source of the performance gain. Appendix~\appref{app:spatial-ablations}{D-B} gives the intervention details.

\begin{figure}[!t]
\centering
\includegraphics[width=.94\columnwidth]{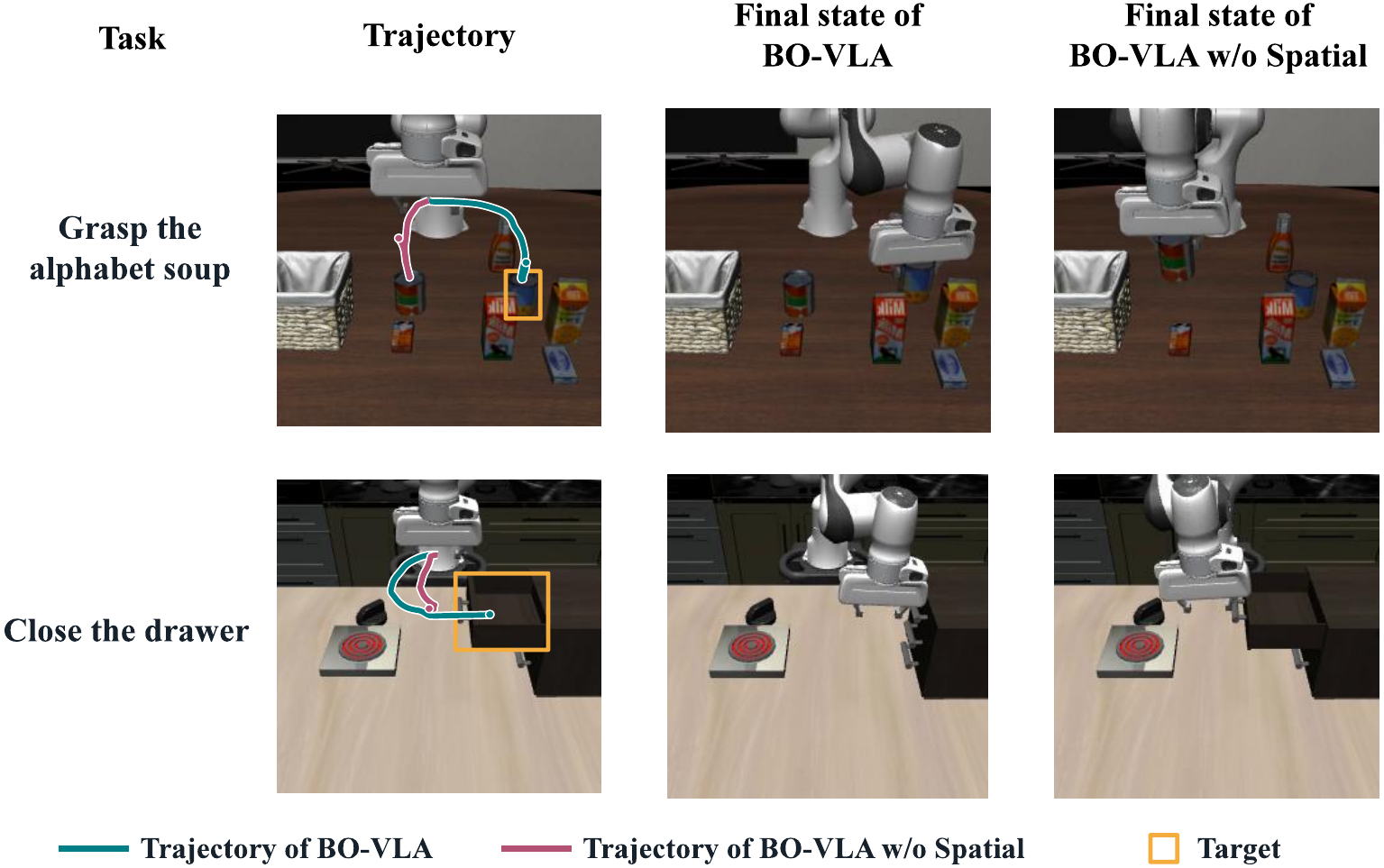}
\caption{\textbf{Object grounding for target selection and motion guidance.} Each row compares BO-VLA with its ablation trained without OG-FiLM (w/o Spatial) from matched initial states. The two rightmost columns show successful BO-VLA outcomes and failed ablation outcomes, respectively. In the top row, BO-VLA grasps the specified soup can, whereas the ablation lifts a different can. In the bottom row, BO-VLA closes the drawer, whereas the ablation stops short of completing the closing motion and leaves it open. Teal and pink curves show the respective end-effector trajectories, and orange boxes mark target regions. The spatial ablation exhibits target confusion and incomplete execution, whereas BO-VLA maintains target-directed motion and completes the intended interactions.}
\label{fig:spatial}
\end{figure}

Matched-state rollouts in Fig.~\ref{fig:spatial} illustrate the resulting difference in control. The spatial ablation exhibits target confusion and incomplete target-directed motion, while BO-VLA completes the illustrated interactions. These trajectories connect improved policy learning with more reliable object selection and motion toward the intended target.

\textbf{Dynamic subtask conditions improve execution.} We examine whether updating the shared subtask condition helps coordinate behavior selection and spatial targeting during multistage execution (Fig.~\ref{fig:ablations}c). Replacing policy and router text with the overall task instruction while retaining online target selection yields 49.56\% (223/450). Fixing the initial subtask and target identity yields 35.78\% (161/450). These comparisons show the value of updating both behavior selection and object grounding with task progress (Appendix~\appref{app:memory-ablation}{D-C}).

We then isolate the contribution of execution memory by removing its feedback while retaining visual history and stage-transition rules. Success decreases from 66.22\% (298/450) to 63.56\% (286/450). The 2.66-point gain shows the benefit of supplying persistent records of completed interactions and object states when selecting subsequent subtasks. Appendices~\appref{app:memory-ablation}{D-C} and~\appref{app:per-task-results}{D-D} give intervention details and per-task results.

\subsection{Broader generalization across task and scene variations}
\label{sec:broad}\label{sec:mesaresults}
We further evaluate compositional generalization on MESA under changes in task structure, object identity, and spatial layout. Table~\ref{tab:mesa} compares BO-VLA with the MESA benchmark baselines, including state-of-the-art VLA models~\citep{mesa}. ID denotes in-distribution tasks, and Aux indicates additional auxiliary training data.

\begin{table}[!t]
\centering\footnotesize
\caption{MESA success rates (\%).}
\label{tab:mesa}
\setlength{\tabcolsep}{2.7pt}
\begin{tabular}{lrrrrrr}\toprule
Method & ID & Spatial & Instance & Composite & Category & Macro\\\midrule
DP & 1.6 & 1.0 & 1.9 & 0.3 & 0.7 & 1.1\\
PG-FM & 30.7 & 35.0 & 22.7 & 17.7 & 7.7 & 22.8\\
GR00T-N1.6 & 25.0 & 23.2 & 22.7 & 15.0 & 14.1 & 20.0\\
$\pi_0$ & 43.1 & 42.2 & 34.0 & 27.5 & 11.6 & 31.7\\
$\pi_0$-FAST & 46.5 & 53.6 & 39.1 & 28.9 & 8.4 & 35.3\\
\piz{} & 62.8 & 68.6 & 55.4 & 46.7 & 26.4 & 52.0\\
DP + Aux & 2.3 & 2.4 & 2.2 & 0.6 & 0.3 & 1.56\\
$\pi_0$ + Aux & 43.4 & 54.4 & 33.2 & 28.8 & 8.7 & 33.70\\
\piz{} + Aux & 59.0 & 69.2 & 53.6 & 45.6 & 23.0 & 50.08\\\midrule
BO-VLA & \textbf{70.11} & \textbf{74.20} & \textbf{62.50} & \textbf{64.60} & \textbf{44.50} & \textbf{63.18}\\\bottomrule
\end{tabular}

\end{table}
BO-VLA achieves 63.18\% macro-average success on MESA, exceeding \piz{}, the strongest baseline in Table~\ref{tab:mesa}, by 11.18 percentage points and improving in every suite, including comparisons with auxiliary-data variants. The largest gains occur on Composite (+17.90 points) and Category (+18.10 points), highlighting improved execution when task structures are recombined or object categories change. Gains on Spatial (+5.60 points) and Instance (+7.10 points) further show that this advantage extends to variation in layout and object appearance.

\begin{figure*}[!t]
\centering
\includegraphics[width=.95\textwidth]{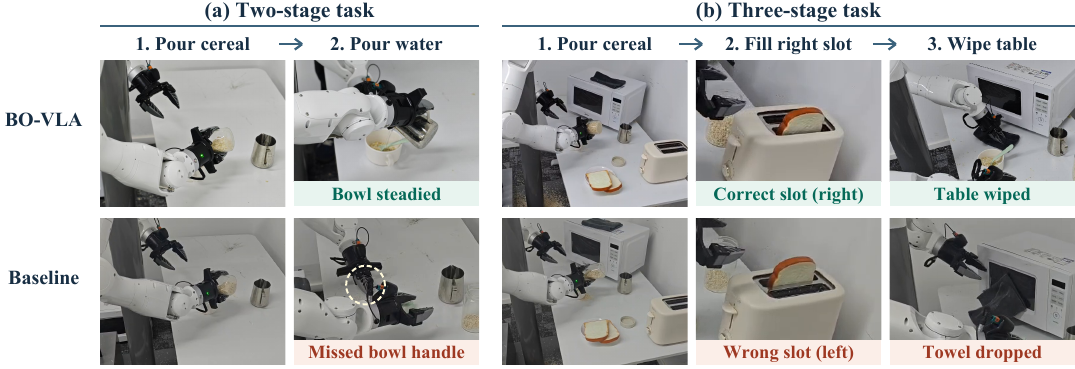}
\caption{\textbf{Real-world compositional generalization of BO-VLA.} BO-VLA adapts familiar manipulation behaviors to different task contexts through object-grounded action generation. (a) After pouring cereal, BO-VLA holds the bowl steady while adding water. The baseline's left gripper (dashed circle) closes without grasping the bowl handle. (b) Following cereal pouring, BO-VLA correctly inserts the bread into the designated right slot and subsequently wipes the table, whereas the baseline selects the wrong slot and drops the towel.}
\label{fig:robot}
\end{figure*}

\subsection{In-domain multitask performance}
\label{sec:libero40results}
On LIBERO-40, BO-VLA completes 1,971 of 2,000 episodes, achieving 98.55\% success compared with the OpenPI~\citep{openpi} reference of 96.85\% for \piz{} (Table~\ref{tab:libero40}). It improves performance in all four suites, with the largest gain on LIBERO-10, from 92.40\% to 96.60\%. These gains extend the benefits of BO-VLA to in-domain multitask manipulation.

\begin{table}[!htbp]
\centering\small
\caption{Task success on LIBERO-40.}
\label{tab:libero40}
\begin{tabular}{lrrr}\toprule
Suite & \piz{} (\%) & BO-VLA successes & BO-VLA (\%)\\\midrule
Spatial & 98.80 & 498 & 99.60\\
Object & 98.20 & 498 & 99.60\\
Goal & 98.00 & 492 & 98.40\\
LIBERO-10 & 92.40 & 483 & 96.60\\\midrule
Overall & 96.85 & 1,971 / 2,000 & 98.55\\\bottomrule
\end{tabular}
\end{table}

\subsection{Real-world compositional generalization}
\label{sec:robot}
We test a TianJi Marvin Pro dual-arm robot on nine out-of-distribution combinations of familiar operations (Fig.~\ref{fig:robot}). Training covers eight individual operations and six compositions. The seven two-stage and two three-stage tests each combine several scored steps (Table~\ref{tab:robot}).

\textbf{Controlled comparison.} Both policies start from the same \piz{} checkpoint and train for ten epochs on 820 clips from 481 demonstrations with matched sampling and backbone learning rates. Both receive task and subtask instructions, head and wrist images, and arm and gripper states. An operator advances prompts under identical criteria. Each policy controls the robot for 20 trials per task from matched poses and layouts. Success requires all steps in order without physical assistance. Score is the fraction of completed steps (Appendix~\appref{app:robot}{F}).

\begingroup
\setlength{\intextsep}{6pt plus 1pt minus 1pt}
\begin{table}[!htbp]
\centering
\caption{Real-robot results on unseen compositions.}
\label{tab:robot}
\footnotesize
\renewcommand{\arraystretch}{1.0}
\setlength{\tabcolsep}{1.5pt}
\begin{tabular*}{\columnwidth}{@{\extracolsep{\fill}}lrrrr@{}}
\toprule
\multicolumn{1}{c}{\multirow{2}{*}{Task sequence}} & \multicolumn{2}{c}{BO-VLA} & \multicolumn{2}{c}{\piz{} baseline}\\
\cmidrule(lr){2-3}\cmidrule(l){4-5}
 & Success & Score & Success & Score\\
\midrule
\multicolumn{5}{@{}l}{\emph{Two-stage compositions}}\\
Pour cereal $\to$ steady bowl and pour water & \textbf{75\%} & \textbf{0.922} & 0\% & 0.522\\
Pour cereal $\to$ open microwave & \textbf{40\%} & \textbf{0.760} & 20\% & 0.350\\
Pour cereal $\to$ wipe table & \textbf{100\%} & \textbf{1.000} & 30\% & 0.725\\
Pour cereal $\to$ insert bread into left slot & \textbf{65\%} & \textbf{0.892} & 15\% & 0.850\\
Pour cereal $\to$ retrieve from right slot & \textbf{75\%} & \textbf{0.860} & 0\% & 0.000\\
Open microwave $\to$ retrieve from left slot & \textbf{55\%} & \textbf{0.813} & 0\% & 0.538\\
Open microwave $\to$ retrieve from right slot & \textbf{60\%} & \textbf{0.800} & 0\% & 0.225\\
\midrule
\multicolumn{5}{@{}l}{\emph{Three-stage compositions}}\\
Pour cereal $\to$ insert left $\to$ insert right & \textbf{40\%} & \textbf{0.863} & 15\% & 0.700\\
Pour cereal $\to$ insert right $\to$ wipe table & \textbf{30\%} & \textbf{0.761} & 5\% & 0.528\\
\midrule
Overall & \textbf{60.00\%} & \textbf{0.852} & 9.44\% & 0.493\\
\bottomrule
\end{tabular*}
\end{table}
\endgroup

\textbf{Behavior reuse.} Pouring cereal is the first stage of seven tasks with different subsequent goals, including adding water and inserting bread into a toaster (Fig.~\ref{fig:robot}). BO-VLA successfully completes this stage in 95.7\% of trials, compared with 52.9\% for the baseline (Appendix~\appref{app:robot}{F}). Behavior-guided routing encourages similar interactions across tasks to share expert parameters, allowing demonstrations from different task contexts to jointly refine reusable control patterns. This facilitates consistent execution of familiar behaviors under different tasks.

\textbf{Object grounding.} Reusing a behavior across tasks also requires adapting its execution to the intended object and destination. In the two-stage left-slot task, both policies reliably grasp the bread, but BO-VLA achieves correct placement in 13 of 18 trials with successful execution through pickup, compared with only 3 of 19 for the baseline. By modulating action queries with subtask-specific spatial maps, OG-FiLM provides the spatial specificity needed to apply a shared behavior to different manipulation targets.

\section{Discussion}
On LIBERO-Skill, spatial grounding improves success by 7.78 percentage points with routed experts and by 0.66 points without them (Fig.~\ref{fig:ablations}a). This difference suggests that grounding is particularly useful when related interactions share control parameters. By routing similar movements to overlapping experts, BO-VLA can learn a shared behavior from demonstrations involving different objects. Grounding lets the policy adapt that behavior to the location of the object or its destination in each scene.

Most of the gain from aligned spatial maps persists when OG-FiLM is disabled at inference (Fig.~\ref{fig:ablations}b), suggesting that grounding shapes how the policy learns to associate movements with their targets. During multistage execution, the relevant behavior and target change as the task progresses. The coordinator uses execution memory to track completed interactions even when their outcomes are no longer visible. As it selects the next subtask, it updates the behavior cue and spatial target together (Fig.~\ref{fig:ablations}c).

\section{Conclusion}
We presented BO-VLA, a VLA framework that combines behavior-guided expert routing with object-grounded action generation. A memory-aware coordinator aligns both mechanisms with the current subtask. BO-VLA outperforms strong baselines on compositional generalization in LIBERO-Skill and MESA and on in-domain multitask manipulation in LIBERO-40. On a dual-arm robot, it also improves execution of unseen two- and three-stage tasks. Together, these results show how a policy can reuse familiar behaviors across objects and recombine them into new task sequences.

The current framework uses an external VLM coordinator to select subtasks from a supplied plan. Object grounding relies on a frozen detector fine-tuned on domain-specific categories. Future work will explore autonomous task planning and open-vocabulary grounding for dual-arm manipulation.

\clearpage
\nobalance
\label{references_start}
\bibliographystyle{plainnat}
\raggedbottom
\interlinepenalty=10000
\bibliography{references}
\ifincludeappendix
\clearpage
\nobalance
\onecolumn
\raggedbottom
\appendices
\section*{Appendix}
\label{appendix_start}
\numberwithin{equation}{section}
\numberwithin{table}{section}
\numberwithin{figure}{section}
\renewcommand{\theequation}{\Alph{section}.\arabic{equation}}
\renewcommand{\thetable}{\Alph{section}.\arabic{table}}
\renewcommand{\thefigure}{\Alph{section}.\arabic{figure}}

\section{Architecture and Parameterization}
\label{app:method}

\subsection{Router and expert parameterization}
\label{app:router}
A frozen MPNet encoder~\citep{mpnet} maps each behavior-pattern prompt to a 768-dimensional embedding. Visual and complete-language prefix features are pooled separately with modality masks and concatenated with the behavior embedding. The router receives detached prefix features, so its auxiliary supervision updates routing parameters while the action objective continues to fine-tune the shared vision-language backbone.

The implementation of Eq.~\eqref{eq:moe} uses eight experts with Top-2 selection and rank-16 adapters. For a projection of widths $d_{\rm in}$ and $d_{\rm out}$, the factors have shapes $A_e\in\mathbb R^{16\times d_{\rm in}}$ and $B_e\in\mathbb R^{d_{\rm out}\times16}$. Each adapted projection has its own factors, while the selected experts and mixture weights are shared across the decoder. Adapters augment the query/output attention projections and gate/up/down feed-forward projections in all 18 layers. Shared projection weights remain trainable. Initializing $B_e$ to zero makes each adapter's initial contribution zero, preserving the pretrained projection.

\subsection{Detection, instance binding, and spatial maps}
\label{app:grounding}
For LIBERO-Skill, we fine-tune a YOLO detector on annotated images from LIBERO-90. For LIBERO-40 and MESA, we fine-tune separate detectors on annotated images from their respective demonstration datasets. The detectors localize objects and articulated parts and remain frozen throughout policy training and evaluation.

At each observation, instance binding resolves the current subtask's object references against RGB detections, selecting the manipulated object and its reference object or destination. Instance identities are maintained across observations, while their locations are updated from RGB evidence. Replayed simulator geometry supports offline instance and localization checks, while the policy maps retain the detector's RGB-derived coordinates. Unresolved role assignments produce empty spatial channels. For LIBERO-Skill, detection uses input size 640, confidence threshold 0.25, nonmaximum-suppression IoU threshold 0.7, and at most 100 detections per image.

For role $r\in\{\text{Object},\text{Target}\}$, let $\mathcal B_r$ contain its selected rectangles and let $c_b\in[0,1]$ be the confidence of box $b$. For a unit-area pixel cell $p$, the coverage mask is
\begin{equation}
 M_r(p)=\max\!\left(\{0\}\cup\{c_b\,\operatorname{area}(p\cap b):b\in\mathcal B_r\}\right).
\end{equation}
The zero element gives $M_r(p)=0$ when no box is assigned. Each mask undergoes the RGB observation's geometric transformation and is average-pooled to an $8\times8$ grid. The two roles occupy separate channels. The reported configurations populate the external-camera maps and leave the wrist-map slots zero, while both camera images enter the policy. The maps are supplied separately from RGB, without drawing their boxes or masks on the policy images. Training image transformations are specified in Appendix~\ref{app:supervision}.

\subsection{OG-FiLM implementation and initialization}
\label{app:ogfilm}
The spatial encoder in Eq.~\eqref{eq:film} is a shared two-layer MLP with 128 hidden units and SiLU activation. Two view slots, two role channels, and $8\times8$ spatial grids give $d_h=256$ inputs. The output width is $2d_q$, where $d_q$ is the query-projection width. The raw network outputs enter the zero-map subtraction and bounded transformation in Eq.~\eqref{eq:film}; the resulting vector is split into $\gamma_t$ and $\beta_t$. We use $c=0.25$ and initialize the output head to zero.

The coefficient generator is shared across decoder layers, while each layer learns an independent modulation strength
\begin{equation}
 a_\ell=\sigma\!\left(\operatorname{logit}(a_0)+u_\ell\right),
 \qquad u_\ell=0\ \text{at initialization}.
\end{equation}
Here, $\sigma$ is the logistic sigmoid, $\operatorname{logit}(a)=\log(a/(1-a))$, and $u_\ell$ is a trainable offset. We use $a_0=0.10$ for LIBERO-Skill and MESA and $0.15$ for LIBERO-40. These strengths are initialized independently of the zero output head, which makes the initial query transformation the identity. Modulation is applied after expert composition and before attention-head reshaping and positional processing, as specified by Eq.~\eqref{eq:query}.

\subsection{Parameter accounting}
\label{app:parameter-counts}
Table~\ref{tab:app-parameters} gives the component counts underlying the overhead reported in Sec.~\ref{sec:setup}. For the set $\mathcal J_{\rm proj}$ of adapted projections, $N$ experts of rank $\rho$ add
\begin{equation}
 P_{\rm experts}=N\rho\sum_{j\in\mathcal J_{\rm proj}}
 \left(d_{{\rm in},j}+d_{{\rm out},j}\right).
 \label{eq:app-expert-count}
\end{equation}
Here, $d_{{\rm in},j}$ and $d_{{\rm out},j}$ are the input and output widths of projection $j$, and $\mathcal J_{\rm proj}$ includes the adapted projections in all decoder layers. The count includes all stored expert factors, with two experts activated for each observation.

\begin{table}[H]
\centering\small
\caption{Policy parameter accounting for LIBERO-Skill.}
\label{tab:app-parameters}
\setlength{\tabcolsep}{12pt}
\begin{tabular}{lr}\toprule
Component & Parameters (M)\\\midrule
Base action Transformer (reference) & 427.93\\\midrule
Eight low-rank expert adapters & 49.55\\
Router & 4.87\\
OG-FiLM & 0.56\\\midrule
Total additional policy parameters & 54.98\\\bottomrule
\end{tabular}
\end{table}

The reference comprises the pretrained action Transformer in \piz{}, including its projections and normalization parameters. Action input/output and time-conditioning mappings are outside this denominator. The added-module count covers stored expert factors, router weights, and the spatial encoder with its learned layer strengths. The frozen behavior encoder, detector, and external coordinator are outside this policy-module accounting. The shared backbone is jointly fine-tuned, so the additional-parameter count is distinct from the total number of trainable parameters.

\section{Training Data, Supervision, and Optimization}
\label{app:training}\label{app:implementation}

\subsection{Data and supervision}
\label{app:supervision}
For LIBERO-Skill, the released SkillNet segmentation supplies the initial temporal organization~\citep{skillnet}. Operation labels are aligned with the demonstrations and reviewed using source-trajectory replay, contact and articulation evidence, and recorded RGB observations. The general interaction goals in Table~\ref{tab:behavior-taxonomy} are instantiated through dataset-specific routing prompts and contrastive labels. For each training sample, the observation at the start of the action chunk determines the subtask, routing label, and object-role queries. This common timestamp aligns all conditions with the action target.

The reviewed supervision cache preserves the original RGB observations, actions, and language. Annotation-quality masks determine eligibility for auxiliary supervision. Training and evaluation use the same behavior vocabulary and object-role definitions. Spatial maps follow the RGB detection and instance-binding procedure in Appendix~\ref{app:grounding}.

LIBERO-Skill uses demonstrations from 89 source tasks with uniform frame sampling. LIBERO-40 uses uniform sampling over its 40 training tasks. MESA balances tasks and episodes within its stage-sampling structure. Training retains the complete task and available subtask conditions.

For LIBERO-Skill, RGB observations are resized with aspect-ratio preservation and padded to $224\times224$. External images receive a random crop of approximately 95\% of the side length and a rotation in $[-5^\circ,5^\circ]$. Wrist images retain their geometry. Brightness, contrast, and saturation factors are sampled from $[0.7,1.3]$, $[0.6,1.4]$, and $[0.5,1.5]$, respectively. Spatial maps share the RGB crop and rotation, while color transforms apply only to RGB. Actions use the source-data quantile normalization.

\subsection{Action targets and objectives}
\label{app:objectives}
Let $\mathbf A\in\mathbb R^{L\times D}$ be a normalized action target with $L$ positions and policy action width $D$. The complete condition is $\mathcal C_t=(o_t,x_t,g,s_t,b_t,H_t)$, with $b_t,H_t$ derived as in the main text. Noise $\epsilon$ has the same shape as $\mathbf A$ and independent standard-normal entries. Flow time $\tau\in[0,1]$ follows the backbone's training distribution. The vector field $v_\theta$ predicts the flow velocity, where $\theta$ comprises the trainable policy parameters.

For LIBERO-Skill, a chunk beginning at frame $t$ in a segment with inclusive endpoint $t_{\rm end}$ uses $a_{\min(t+j,t_{\rm end})}$ at offset $j\in\{0,\ldots,L-1\}$. The seven physical action coordinates are padded to policy width $D=32$. When fewer than ten actions remain, the final segment action fills the remaining target positions, and all ten positions enter the action loss. A sample from the following segment uses that segment's observation and subtask condition.

Boundary handling follows the dataset adapters. LIBERO-40 clamps target indices at the episode endpoint and takes the subtask from the chunk's initial observation. MESA supervises the contiguous valid prefix within the current operation. Remaining slots are assigned the sampled noise and excluded from the loss. These constructions preserve the alignment between the sampled observation, its condition, and the supervised action target.

Let $\mathcal J\subseteq\{0,\ldots,L-1\}$ be the nonempty set of supervised action positions. Define $\widetilde{\mathbf A}_j=\mathbf A_j$ for $j\in\mathcal J$ and $\widetilde{\mathbf A}_j=\epsilon_j$ otherwise. The noisy input is $Z_\tau=(1-\tau)\widetilde{\mathbf A}+\tau\epsilon$. Conditional flow matching~\citep{flowmatching} minimizes
\begin{equation}
 \mathcal L_{\rm act}=\mathbb E\!\left[
 \frac{1}{|\mathcal J|D}\sum_{j\in\mathcal J}
 \left\|[v_\theta(Z_\tau,\tau\mid\mathcal C_t)]_j
 -(\epsilon_j-\mathbf A_j)\right\|_2^2\right].
 \label{eq:app-action}
\end{equation}
The expectation is over training examples, noise, and flow time. The squared norm sums over action coordinates, so the loss averages over supervised positions and policy action coordinates. The backbone's action normalization and flow-time sampling are retained.

For the pattern loss, center each pre-selection score vector as $\widetilde r_i=r_i-\frac{1}{N}(\sum_{e=1}^{N}r_{i,e})\mathbf 1_N$, where $\mathbf 1_N$ is the all-ones vector. Normalize with $\bar r_i=\widetilde r_i/\max(\|\widetilde r_i\|_2,\varepsilon_{\rm norm})$, where $\varepsilon_{\rm norm}>0$ is a numerical floor. This leaves an all-equal score vector at zero rather than dividing by zero. The temperature is $T=0.2$. In LIBERO-Skill, comparison candidates exclude the same episode, the same task group, and quality-ineligible labels. Anchors require at least one positive and one negative.

Switch-style balancing uses a comparison panel $\mathcal B$ gathered across training ranks. For $G$ represented task groups, let $g_i$ be sample $i$'s group and $n_{g_i}$ its sample count in the panel. Weights $w_i=1/(G n_{g_i})$ sum to one and assign equal total weight to each group. For $N$ experts and $k$ selected experts per sample, the loss is
\begin{equation}
\begin{aligned}
 \mathcal L_{\rm bal}&=N\sum_{e=1}^{N}F_eP_e,\\
 F_e&=\sum_{i\in\mathcal B}w_i\frac{\ind[e\in\mathcal E_i]}{k},\\
 P_e&=\sum_{i\in\mathcal B}w_i\operatorname{softmax}(r_i)_e.
\end{aligned}
\label{eq:app-balance}
\end{equation}
Here, $N=8$, $k=2$, and $\ind[\cdot]$ is the indicator function. The detached frequency $F_e$ measures the weighted fraction of selected expert slots assigned to $e$, and $P_e$ is its mean probability under the softmax over all experts. These all-expert probabilities differ from the selected-expert mixture weights $p_{t,e}$ in Eq.~\eqref{eq:moe}. Balancing operates across the panel without requiring each behavior pattern to use experts uniformly. The nominal pattern and balancing coefficients are 0.1 and 0.01, respectively.

Let $\psi$ be the router parameters, $g_{\rm pat}=\nabla_\psi(0.1\mathcal L_{\rm pat})$, and $g_{\rm bal}=\nabla_\psi(0.01\mathcal L_{\rm bal})$. After distributed gradient averaging, the auxiliary update is
\begin{equation}
 g_{\rm aux}=g_{\rm pat}+\alpha g_{\rm bal},\qquad
 \alpha=\min\!\left(1,\frac{0.05\|g_{\rm pat}\|_2}{\max(\|g_{\rm bal}\|_2,10^{-30})}\right).
\end{equation}
The scalar $\alpha$ caps the balancing-gradient norm at 5\% of the pattern-gradient norm, with $10^{-30}$ preventing division by zero. The effective coefficients in Eq.~\eqref{eq:objective} are therefore $\lambda_{\rm pat}=0.1$ and $\lambda_{\rm bal}=0.01\alpha$. The norm-based coefficient is held fixed during gradient assembly. Both auxiliary updates are skipped when no valid semantic anchor exists, and auxiliary gradients affect router parameters only.

For MESA, comparison eligibility in Eq.~\eqref{eq:contrast} includes all valid non-self samples. Singleton patterns receive a second router-hidden feature view with dropout probability 0.1. The selected-expert mixture is additionally bounded so that its larger weight is at most 0.9 and the two weights sum to one. This is the MESA-specific constraint on the normalized mixture described in Sec.~\ref{sec:method}.

\subsection{Initialization and optimization}
\label{app:optimization}
The policy backbone starts from public pretrained \piz{} weights~\citep{pi05,openpi} with an empty AdamW state. Adapter and spatial initialization follow Appendices~\ref{app:router} and~\ref{app:ogfilm}. Table~\ref{tab:app-training} lists the dataset-specific configurations, including EMA selection and the scope of gradient clipping. The clipping threshold is 1.0, and the detector and behavior encoder remain frozen.

\begin{table}[H]
\centering\small
\caption{Training configurations.}
\label{tab:app-training}
\setlength{\tabcolsep}{5pt}
\begin{tabular}{p{.34\textwidth}ccc}\toprule
Setting & LIBERO-Skill & MESA & LIBERO-40\\\midrule
Optimizer updates & 20,000 & 30,000 & 30,000\\
Global batch size & 32 & 256 & 128\\
Training seed & 42 & 42 & 42\\
EMA decay & 0.99 & None & 0.999\\
Physical action dimension & 7 & 8 & 7\\
Predicted chunk length & 10 & 20 & 10\\
AdamW $\beta_1,\beta_2$ & $(0.9,0.95)$ & $(0.9,0.95)$ & $(0.9,0.95)$\\
AdamW $\epsilon$ & $10^{-8}$ & $10^{-8}$ & $10^{-8}$\\
Weight decay & $10^{-10}$ & $0.01$ & $10^{-10}$\\
Gradient clipping scope & Global & Per parameter group & Global\\
Inference parameter selection & Final EMA & Final weights & Final EMA\\\bottomrule
\end{tabular}
\end{table}

Table~\ref{tab:app-lr} specifies the peak learning rate, final rate, and warmup updates in that order within each cell. Learning rates follow cosine decay after warmup, except for the MESA vision-language backbone, which remains at its peak until update 10,000 before decaying.

\begin{table}[H]
\centering\small
\caption{Learning-rate schedules.}
\label{tab:app-lr}
\setlength{\tabcolsep}{4pt}
\begin{tabular}{lccc}\toprule
Parameter group & LIBERO-Skill & MESA & LIBERO-40\\\midrule
Vision-language backbone & $2.5\!\times\!10^{-5}/2.5\!\times\!10^{-6}/1000$ & $10^{-5}/10^{-6}/2000$ & $5\!\times\!10^{-5}/5\!\times\!10^{-6}/1000$\\
Action backbone & $2.5\!\times\!10^{-5}/2.5\!\times\!10^{-6}/1000$ & $2.5\!\times\!10^{-5}/2.5\!\times\!10^{-6}/2000$ & $5\!\times\!10^{-5}/5\!\times\!10^{-6}/1000$\\
Expert factors & $10^{-4}/10^{-5}/500$ & $10^{-4}/10^{-5}/1000$ & $10^{-4}/10^{-5}/500$\\
Router & $10^{-4}/10^{-5}/500$ & $2.5\!\times\!10^{-5}/2.5\!\times\!10^{-6}/2000$ & $10^{-4}/10^{-5}/500$\\
Spatial modulation & $10^{-4}/10^{-5}/500$ & $10^{-4}/10^{-5}/500$ & $10^{-4}/10^{-5}/500$\\\bottomrule
\end{tabular}
\end{table}

The implementation uses fused AdamW, scaled-dot-product attention, compiled batched expert execution, and batched EMA updates when applicable. These execution optimizations preserve the training objective, global batch, and update budget. Gradient checkpointing is enabled where required by the larger MESA and LIBERO-40 batches.

\subsection{Component variants and baselines}
\label{app:variants}
For the configurations in Table~\ref{tab:components}, removing a module also removes its parameters and optimizer groups. M-R removes the router's behavior-pattern input while retaining applicable auxiliary supervision. Its intervention therefore differs from removing the direct contrastive gradient, defined in Appendix~\ref{app:pattern-ablation}. The \piz{} baseline uses the overall task instruction, while SkillNet uses its released policy. The BO-VLA component variants share the source demonstrations, sampling, and training budget in this appendix.

\clearpage

\section{Evaluation and Subtask Coordination}
\label{app:evaluation}

\subsection{Benchmarks, action horizons, and metrics}
\label{app:eval-settings}
The benchmarks and primary metrics follow Sec.~\ref{sec:setup}. MESA's 140 tasks comprise 70 in-distribution tasks, 10 spatial-generalization tasks, and 20 tasks in each of Instance, Composite, and Category. LIBERO-40 has ten tasks per suite. Table~\ref{tab:app-eval} adds the execution horizons, budgets, and reset settings used for the reported evaluations.

\begin{table}[H]
\centering\small
\caption{Execution and evaluation settings.}
\label{tab:app-eval}
\setlength{\tabcolsep}{5pt}
\begin{tabular}{p{.34\textwidth}ccc}\toprule
Setting & LIBERO-Skill & MESA & LIBERO-40\\\midrule
Tasks / episodes & 9 / 450 & 140 / 7,000 & 40 / 2,000\\
Predicted / executed actions & 10 / 5 & 20 / 5 & 10 / 10\\
Flow integration steps & 10 & 10 & 10\\
Coordinator interval (executed actions) & 20 & 20 & 20\\
Action budget & 1,600 & $500+300\times$ completed subtasks & 220 / 280 / 300 / 520\\
Settling actions & 10 & Native reset & 10\\
Primary aggregation & All episodes & Equal-weight suite mean & All episodes\\\bottomrule
\end{tabular}
\end{table}

The predicted and executed action counts in Table~\ref{tab:app-eval} specify the receding-horizon execution described in Sec.~\ref{sec:method}. Settling actions precede the scored LIBERO control sequence, and the MESA action budget increases with completed subtasks. The LIBERO-40 budgets are ordered as Spatial, Object, Goal, and LIBERO-10. LIBERO-Skill uses the full official reset prefix, environment seed 7, and policy seed $1000+\mathrm{episode}$. Matched comparisons share task and initial-state identities. MESA retains native joint-position control at 20\,Hz, an implicit integrator with a 1\,ms physics timestep, and the benchmark's 20-step success replay. Its suite-macro success rate is $\frac{100}{5}\sum_{j=1}^{5}S_j/N_j$, where $S_j$ and $N_j$ are the successful and evaluated episode counts in suite $j$.

\subsection{Task plans and transition criteria}
\label{app:task-plans}
The supplied LIBERO-Skill plans are expanded into the transition criteria in Table~\ref{tab:app-transitions}. The coordinator evaluates these criteria from causal image history and entity memory. They determine the next subtask, while the benchmark's complete-task predicates determine episode success. Task identifiers follow Table~\ref{tab:skill}.

\begin{table}[H]
\centering\small
\caption{Subtask completion evidence on LIBERO-Skill.}
\label{tab:app-transitions}
\begin{tabular}{cp{.84\textwidth}}\toprule
Task & Evidence for proceeding through the subtask sequence\\\midrule
T01 & Soup can lifted $\rightarrow$ released inside basket $\rightarrow$ distinct tomato-sauce can lifted $\rightarrow$ released inside basket.\\
T02 & Top drawer open $\rightarrow$ named bowl lifted $\rightarrow$ bowl released and supported on plate.\\
T03 & Named bowl lifted $\rightarrow$ released inside bottom drawer $\rightarrow$ that drawer closed.\\
T04 & Top drawer closed $\rightarrow$ named bowl lifted $\rightarrow$ bowl released and supported on plate.\\
T05 & Top drawer closed $\rightarrow$ microwave door closed.\\
T06 & Initially middle bowl lifted $\rightarrow$ released and supported on initially back bowl $\rightarrow$ top drawer open.\\
T07 & Named bowl lifted $\rightarrow$ released and supported on plate $\rightarrow$ microwave door closed.\\
T08 & Top drawer closed $\rightarrow$ stove turned off.\\
T09 & Named bowl lifted $\rightarrow$ released and supported on plate $\rightarrow$ microwave door open.\\\bottomrule
\end{tabular}
\end{table}

Transition criteria distinguish object identity, lift, release, support, and articulated-part configuration. Lift requires separation from the original support, and placement requires release at the specified destination. Progression follows completed conditions. Returning to an earlier stage requires visible evidence of an unmet or broken prerequisite, and the last stage remains active after completion. The task rules and memory schema were developed using earlier recorded rollouts and fixed across the reported LIBERO-Skill component evaluations.

\subsection{Coordinator inputs and outputs}
\label{app:coordinator-interface}
For LIBERO-Skill, each request contains the task plan, transition criteria, previous stage estimate, entity memory, and at most four causal observation groups. These groups are the initial scene, the latest accepted forward-transition anchor, the preceding request, and the current observation. Duplicate timestamps are merged. External-camera images precede wrist-camera images, with chronological ordering within each view. Current observations and retained anchors use $512\times512$ images, and preceding-request images use $256\times256$.

Each entity-memory record has a \texttt{state} and a \texttt{basis}. The basis is \texttt{observed} for evidence in the current images, \texttt{retained} for an earlier observation preserved through occlusion, or \texttt{uncertain} for an \texttt{unknown} state. Memory starts empty at each episode and is revised when visual evidence contradicts an earlier estimate.

The coordinator uses a pretrained VLM with temperature 0, nonstreaming requests, and JSON-object output. LIBERO-Skill uses a maximum of 128 output tokens. A request asks the model to update observed entity states and then identify the next unfinished operation. The response contains exactly two top-level fields, \texttt{memory} and \texttt{stage}, with task-specific entity names and state vocabularies.

For example, a T01 request includes the four-stage plan in
Table~\ref{tab:app-transitions}, the previous stage, entity memory,
and the available image timelines. When the images confirm that
the soup can has been released inside the basket while the
tomato-sauce can remains outside, the coordinator records these
states and selects stage~3, grasping the tomato-sauce can.
The corresponding response contains the following fields:

\begin{lstlisting}[style=plannerjson]
{
  "memory": {
    "soup":   {"state": "in_basket", "basis": "observed"},
    "tomato": {"state": "outside",   "basis": "observed"}
  },
  "stage": 3
}
\end{lstlisting}
The receiver validates the integer stage range and the memory schema separately. If both are valid, it accepts the stage and memory together. If the stage is valid but the new memory is malformed, it accepts the stage with the previous memory. Invalid stages, reasoning output, and responses associated with another episode are rejected. The accepted stage selects the policy's current subtask, and accepted memory is carried into the next request. Timing constraints apply to all accepted updates as specified below.

\subsection{Asynchronous execution and benchmark adaptations}
\label{app:async}
Coordination requests follow the schedule and limits in Table~\ref{tab:app-planner-timing}. While a request is pending, the action policy continues with the most recently accepted stage. Accepted updates are committed at an action-block boundary, jointly updating the behavior prompt and object-role queries. Arrival age and total age are measured from the request observation, and commitment must satisfy the total-age limit. Rejected or expired requests leave the accepted condition unchanged.

\begin{table}[H]
\centering\small
\caption{Asynchronous coordination timing.}
\label{tab:app-planner-timing}
\begin{tabular}{p{.53\textwidth}p{.34\textwidth}}\toprule
Setting & Value\\\midrule
Request interval & 20 executed actions\\
Concurrent requests per episode & 1\\
HTTP / transport timeout & 8 / 10 seconds\\
Maximum arrival age & 10 seconds\\
Boundary-wait allowance & 3 seconds\\
Maximum observation age at commitment & 13 seconds\\
Timeout, rejected, or expired response & Retain last accepted stage and memory\\
Per-request retries & None\\\bottomrule
\end{tabular}
\end{table}

LIBERO-Skill uses the entity-memory interface above. LIBERO-40 uses its task-specific asynchronous stage planner with the action horizons in Table~\ref{tab:app-eval}. MESA uses a task-specific state-slot planner and transition verification with up to 160 output tokens. Its verification combines visual estimates with robot end-effector and gripper measurements. The resulting slot estimates are projected to a stage integer. Each benchmark frontend is held fixed across its corresponding component comparisons.

\clearpage

\section{Supplementary Ablation Protocols and Results}
\label{app:supplementary-ablations}
Table~\ref{tab:app-additional-ablations} records the intervention results discussed in Sec.~\ref{sec:mechanisms}, together with the spatial-map translation condition. All use the nine LIBERO-Skill tasks and 50 official initial states per task. Training interventions follow Appendix~\ref{app:optimization}; inference interventions use the trained BO-VLA checkpoint. Perception and evaluation follow Appendices~\ref{app:grounding} and~\ref{app:evaluation}, with only the specified condition changed. The BO-VLA reference is shared with Table~\ref{tab:skill}.

\begin{table}[H]
\centering\small
\caption{Intervention results on LIBERO-Skill.}
\label{tab:app-additional-ablations}
\setlength{\tabcolsep}{7pt}
\begin{tabular}{llrr}\toprule
Intervention stage & Condition & Successes / 450 & Success (\%)\\\midrule
Reference & BO-VLA & 298 & 66.22\\
Training & Without direct pattern-contrastive gradient & 243 & 54.00\\
Training & Spatial maps shuffled across samples & 259 & 57.56\\
Inference & Overall-task text with online target selection & 223 & 49.56\\
Inference & Fixed initial subtask and target identity & 161 & 35.78\\
Inference & Without execution-memory feedback & 286 & 63.56\\
Inference & OG-FiLM disabled & 294 & 65.33\\
Inference & Spatial-map positions translated & 296 & 65.78\\\bottomrule
\end{tabular}
\end{table}

\subsection{Behavior-pattern supervision}
\label{app:pattern-ablation}
The behavior-supervision intervention removes $g_{\rm pat}$ from the router update in Appendix~\ref{app:objectives}, leaving $g_{\rm aux}=\alpha g_{\rm bal}$. The contrastive gradient norm is still computed to keep the balancing-gradient cap unchanged. Action learning, the behavior prompt, and expert capacity are retained. This isolates the direct contrastive update from the removal of the prompt in M-R. The resulting routing profiles are analyzed in Appendix~\ref{app:routing-analysis}.

\subsection{Spatial alignment during learning and inference}
\label{app:spatial-ablations}
During training, complete spatial-map tensors are permuted across the global batch by a nonzero cyclic shift. All role and view channels use the same donor observation. This preserves the map values while changing their association with the receiving RGB observations, language, behavior labels, and action targets. Evaluation restores correctly aligned maps.

The inference-time conditions retain the trained BO-VLA weights and execution memory. Disabling OG-FiLM removes its query modulation, giving $q'_{t,\ell}=q_{t,\ell}$ in Eq.~\eqref{eq:query}. The translation condition instead shifts each $8\times8$ spatial input by four cells along both axes with cyclic wraparound. It preserves map values and role/view identities while changing the indicated locations. Both interventions affect only the policy's spatial conditioning, with the coordinator's original images and task conditions retained.

\subsection{Subtask conditions and execution memory}
\label{app:memory-ablation}
The overall-task condition replaces the policy and router text with the complete task instruction while retaining online target selection. The fixed-initial condition holds the initial subtask and target identity fixed throughout the episode. These are the two subtask-condition interventions in Fig.~\ref{fig:ablations}c.

The memory condition resets the coordinator's entity-memory input to its empty initial state at every request. Task rules, previous-stage conditioning, visual-history selection, output schema, and action-boundary commitment are retained. This intervention changes memory feedback while preserving the remaining coordination interface in Appendix~\ref{app:coordinator-interface}.

\subsection{Per-task results}
\label{app:per-task-results}
Table~\ref{tab:app-additional-tasks} provides the per-task counts for the two training interventions, memory removal, and spatial-map translation. Each task uses 50 matched initial states, with identifiers from Table~\ref{tab:skill}. The reference row is included for direct comparison.

\begin{table}[H]
\centering\small
\caption{Per-task ablation results (50 episodes per task).}
\label{tab:app-additional-tasks}
\setlength{\tabcolsep}{5pt}
\begin{tabular}{lrrrrrrrrrr}\toprule
Condition & T01 & T02 & T03 & T04 & T05 & T06 & T07 & T08 & T09 & Total\\\midrule
BO-VLA reference & 47 & 50 & 33 & 46 & 4 & 19 & 48 & 19 & 32 & 298\\
Without direct pattern-contrastive gradient & 32 & 49 & 23 & 45 & 4 & 30 & 45 & 2 & 13 & 243\\
Spatial maps shuffled during training & 44 & 47 & 25 & 45 & 3 & 20 & 36 & 3 & 36 & 259\\
Without execution-memory feedback & 43 & 50 & 32 & 47 & 5 & 22 & 47 & 13 & 27 & 286\\
Spatial-map positions translated & 42 & 50 & 36 & 45 & 6 & 21 & 46 & 15 & 35 & 296\\\bottomrule
\end{tabular}
\end{table}

\clearpage

\section{Behavior--Object Expert Routing Analysis}
\label{app:routing-analysis}
\subsection{Comparison and aggregation}
The comparison uses the BO-VLA and no-direct-contrastive-gradient policies defined in Appendix~\ref{app:pattern-ablation}. Both are evaluated on the same 450 official initial states with matched policy seeds. All successful and failed episodes contribute, yielding 72,858 action blocks for BO-VLA and 87,841 for the comparison model.

Each row in Fig.~\ref{fig:app-behavior-object} corresponds to a concrete subtask, grouped by its interaction goal and object or destination. At action block $u$, let $p^{(v,s)}_{u,e}$ be expert $e$'s mixture weight for subtask $s$ in episode $v$, with zero weight for unselected experts. We average within each episode--subtask group and then equally across episodes reaching that subtask:
\begin{equation}
 \bar p_{s,e}=\frac{1}{|\mathcal V_s|}\sum_{v\in\mathcal V_s}
 \left(\frac{1}{|\mathcal U_{v,s}|}\sum_{u\in\mathcal U_{v,s}}p^{(v,s)}_{u,e}\right).
 \label{eq:app-routing-aggregation}
\end{equation}
For each model, $\mathcal V_s$ contains episodes in which subtask $s$ is executed, and $\mathcal U_{v,s}$ contains the corresponding action blocks. Each episode reaching that subtask contributes equally to its row, regardless of duration. The 18 rows use the same subtask and router-condition definitions across models and are grouped by interaction goal. Each column denotes an expert within its own model; expert identities are not aligned between the independently trained policies.

\begin{figure}[H]
\centering
\includegraphics[width=.84\textwidth]{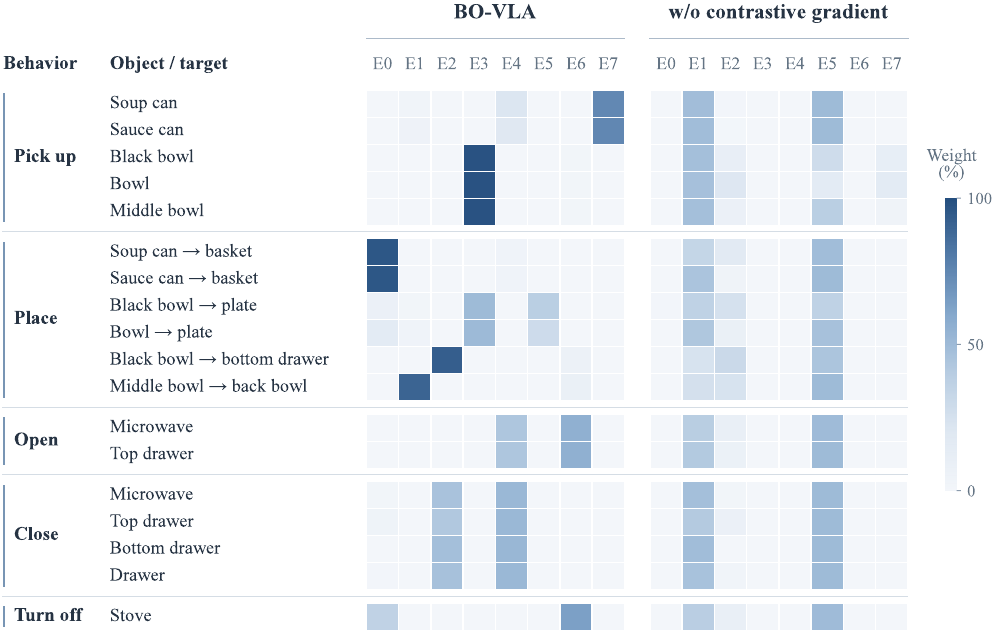}
\caption{\textbf{Behavior--object routing with and without contrastive supervision.} Rows group concrete subtasks by interaction goal and object or destination. Columns are expert indices within each model. Color shows the mean mixture weight under Eq.~\eqref{eq:app-routing-aggregation}, displayed as percentages on the same 0--100\% scale in both panels. The comparison retains behavior prompts and expert capacity while removing the direct pattern-contrastive gradient in the right panel.}
\label{fig:app-behavior-object}
\end{figure}

\subsection{Interpreting the routing structure}
The grouped rows expose two aspects of parameter sharing. Within an interaction goal, overlapping expert weights across different object bindings indicate reuse of learned adaptations. Differences among the rows show that this reuse coexists with distinct mixtures for different concrete subtasks. Across interaction goals, the distributions reveal how the same expert pool supports multiple forms of interaction.

The comparison without the direct contrastive gradient has more similar profiles across these groups, concentrating many interactions on a common subset of experts. Read alongside the fixed-capacity comparison in Appendix~\ref{app:pattern-ablation}, the heatmap relates the success-rate difference to how expert capacity is shared across behavior--object combinations. The plotted values are episode-averaged mixture weights under Eq.~\eqref{eq:app-routing-aggregation}, rather than dominant-pair frequencies.

\clearpage
\section{Real-World Compositional Generalization}
\label{app:robot}
\setlength{\intextsep}{7pt plus 1pt minus 1pt}
\setlength{\parskip}{1pt plus 1pt minus 1pt}
\subsection{Robot platform and demonstrations}
\label{app:robot-control}
A head camera captures the workspace, and two wrist cameras provide close-up views of hand--object interactions (Fig.~\ref{fig:robot-views}). Each arm contributes seven joint positions and one gripper opening to the 16-dimensional state. The policy predicts 50 commands per query. The controller converts joint offsets relative to the start of each chunk into absolute targets, blends overlapping predictions, and issues commands at 30\,Hz. Gripper targets specify absolute openings.

\begin{figure}[H]
\centering
\includegraphics[width=.91\textwidth]{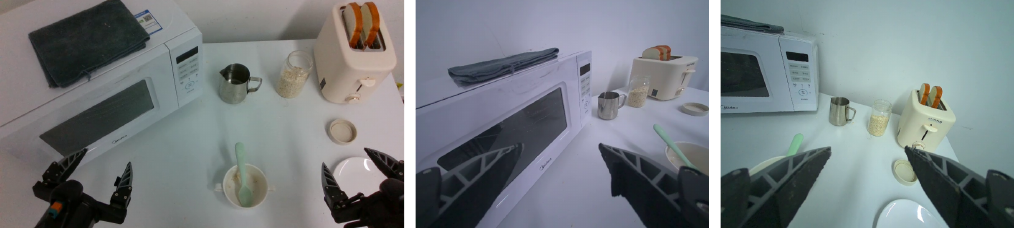}
\caption{\textbf{Visual observations at a single policy step.} The images show the head, left wrist, and right wrist views, from left to right.}
\label{fig:robot-views}
\end{figure}

\textbf{Training tasks.} A demonstration can contribute both a complete sequence and clips of its constituent operations. The eight individual operations and six compositions in Table~\ref{tab:robot-train} use 33 distinct subtask prompts. The test compositions preserve familiar objects and operations while changing their order or context. For example, the robot learns to insert bread into both slots from left to right. At test time, it performs this sequence after pouring cereal.

\begin{table}[H]
\centering\small
\caption{Training tasks on the physical robot. Paired counts follow the order shown.}
\label{tab:robot-train}
\renewcommand{\arraystretch}{1.18}
\setlength{\tabcolsep}{7pt}
\begin{tabular}{llr}\toprule
Type & Ordered operations & Clips\\\midrule
Individual & Pour cereal into the bowl & 52\\
& Steady the bowl and pour water & 30\\
& Open the microwave & 130\\
& Wipe the table & 70\\
& Insert a slice into the left / right slot & 68 / 50\\
& Retrieve a slice from the left / right slot & 100 / 100\\\midrule
Composition & Open the microwave, put the bowl inside, and close the door & 30\\
& Open the microwave, remove the bowl, and close the door & 30\\
& Insert two slices, left then right / right then left & 49 / 31\\
& Retrieve two slices, left then right / right then left & 30 / 50\\\midrule
Total & Eight individual operations and six compositions & 820\\\bottomrule
\end{tabular}
\end{table}

\begin{figure}[H]
\centering
\includegraphics[width=.96\textwidth]{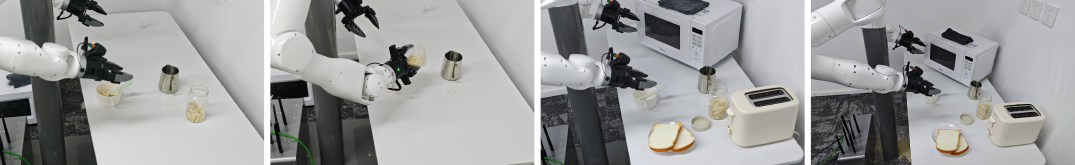}
\caption{\textbf{Representative scenes from the real-robot manipulation tasks.}}
\label{fig:robot-setups}
\end{figure}

\clearpage
\subsection{Dual-arm adaptation and training}
\label{app:robot-policy}
\textbf{Arm-aware routing.} For each subtask, we add a learned embedding of the acting arm to the behavior embedding and normalize the sum. The router combines this representation with visual, language, and proprioceptive features to select one expert pair per action chunk. The decoder jointly predicts commands for both arms and grippers. For example, the left gripper steadies the bowl while the right arm pours water.

\textbf{Routing supervision.} Across demonstrations, positive pairs share both behavior and arm. Different behaviors form negative pairs. We exclude pairs that share a behavior but use opposite arms. For similar motions, the contrastive loss gives more weight to positive pairs and less to negative pairs.

\textbf{Object grounding.} We fine-tune Grounding DINO~\citep{groundingdino} on the breakfast demonstrations and freeze it during policy training and evaluation. For bread insertion and retrieval, we localize the requested slot within the toaster detection in the head view.

\textbf{Training protocol.} We mask action targets beyond intermediate subtask boundaries and repeat the final command at the end of each clip to teach the robot to hold its pose. Both policies receive 16,708 AdamW updates with a global batch size of 256. The backbone learning rate warms up to $2.5\times10^{-5}$ over 835 updates and follows a cosine schedule to $2.5\times10^{-6}$. The routing, expert and spatial modulation parameters use four times the backbone rate.

\subsection{Evaluation and scoring}
\label{app:robot-score}
Both arms start from standby. The operator changes only the subtask prompt. After a failed step, execution continues whenever feasible, without repositioning objects or assisting the robot. Each completed step contributes equally to the score (Table~\ref{tab:robot-rules}). A stage counts toward cumulative completion only if every step up to that point succeeds in order.

\begin{table}[H]
\centering\small
\caption{Scoring rules for the physical operations. Each completed step earns one point before normalization.}
\label{tab:robot-rules}
\renewcommand{\arraystretch}{1.17}
\setlength{\tabcolsep}{5pt}
\begin{tabular}{@{}p{.21\textwidth}p{.72\textwidth}@{}}\toprule
Operation & Steps in execution order\\\midrule
Pour cereal & (1) Lift the jar. (2) Pour into the bowl. (3) Replace and release the jar and return the right arm to standby.\\
Steady and pour & (1) Approach the bowl with the left hand. (2) Grasp the handle. (3) Lift the pitcher. (4) Pour while stabilizing the bowl. (5) Replace and release the pitcher while maintaining the hold. (6) Release the bowl and return both arms to standby.\\
Open microwave & (1) Press the release button. (2) Pull the door open with the left hand.\\
Wipe table & (1) Pick up the towel. (2) Wipe the tabletop. (3) Replace and release the towel on the microwave.\\
Insert bread & (1) Move the left hand beside the toaster. (2) Pick up a slice. (3) Insert it into the specified slot. For a second consecutive insertion, repeat steps 2 and 3.\\
Retrieve bread & (1) Lift the slice from the specified slot. (2) Place and release it on the plate.\\\bottomrule
\end{tabular}
\end{table}

Table~\ref{tab:robot} gives equal weight to the nine compositions on which BO-VLA achieved higher success than the baseline. Table~\ref{tab:robot-tasks} reports cumulative completions by stage for the same tasks.

\begin{table}[H]
\centering
\caption{Cumulative completions in 20 trials per task and policy. Dashes denote absent stages.}
\label{tab:robot-tasks}
\small
\renewcommand{\arraystretch}{1.09}
\setlength{\tabcolsep}{3pt}
\begin{tabular*}{\textwidth}{@{\extracolsep{\fill}}lr rr rr rr@{}}
\toprule
 & & \multicolumn{2}{c}{Through stage 1} & \multicolumn{2}{c}{Through stage 2} & \multicolumn{2}{c}{Through stage 3}\\
\cmidrule(lr){3-4}\cmidrule(lr){5-6}\cmidrule(l){7-8}
Ordered operations & Steps & BO-VLA & Baseline & BO-VLA & Baseline & BO-VLA & Baseline\\
\midrule
\multicolumn{8}{@{}l}{\emph{Two-stage compositions}}\\
Pour cereal, then steady the bowl and pour water & 9 & 20 & 13 & 15 & 0 & --- & ---\\
Pour cereal, then open the microwave & 5 & 20 & 6 & 8 & 4 & --- & ---\\
Pour cereal, then wipe the table & 6 & 20 & 6 & 20 & 6 & --- & ---\\
Pour cereal, then insert bread into the left slot & 6 & 19 & 19 & 13 & 3 & --- & ---\\
Pour cereal, then retrieve bread from the right slot & 5 & 16 & 0 & 15 & 0 & --- & ---\\
Open the microwave, then retrieve bread from the left slot & 4 & 19 & 9 & 11 & 0 & --- & ---\\
Open the microwave, then retrieve bread from the right slot & 4 & 18 & 0 & 12 & 0 & --- & ---\\
\emph{Two-stage total} &  & 132/140 & 53/140 & 94/140 & 13/140 & --- & ---\\
\midrule
\multicolumn{8}{@{}l}{\emph{Three-stage compositions}}\\
Pour cereal, insert bread into the left slot, then the right & 8 & 20 & 17 & 16 & 8 & 8 & 3\\
Pour cereal, insert bread into the right slot, then wipe the table & 9 & 19 & 13 & 16 & 9 & 6 & 1\\
\emph{Three-stage total} &  & 39/40 & 30/40 & 32/40 & 17/40 & 14/40 & 4/40\\
\bottomrule
\end{tabular*}
\end{table}

\clearpage
\subsection{Failure modes in physical execution}
\label{app:robot-failures}
\begin{figure}[H]
\centering
\includegraphics[width=.88\textwidth]{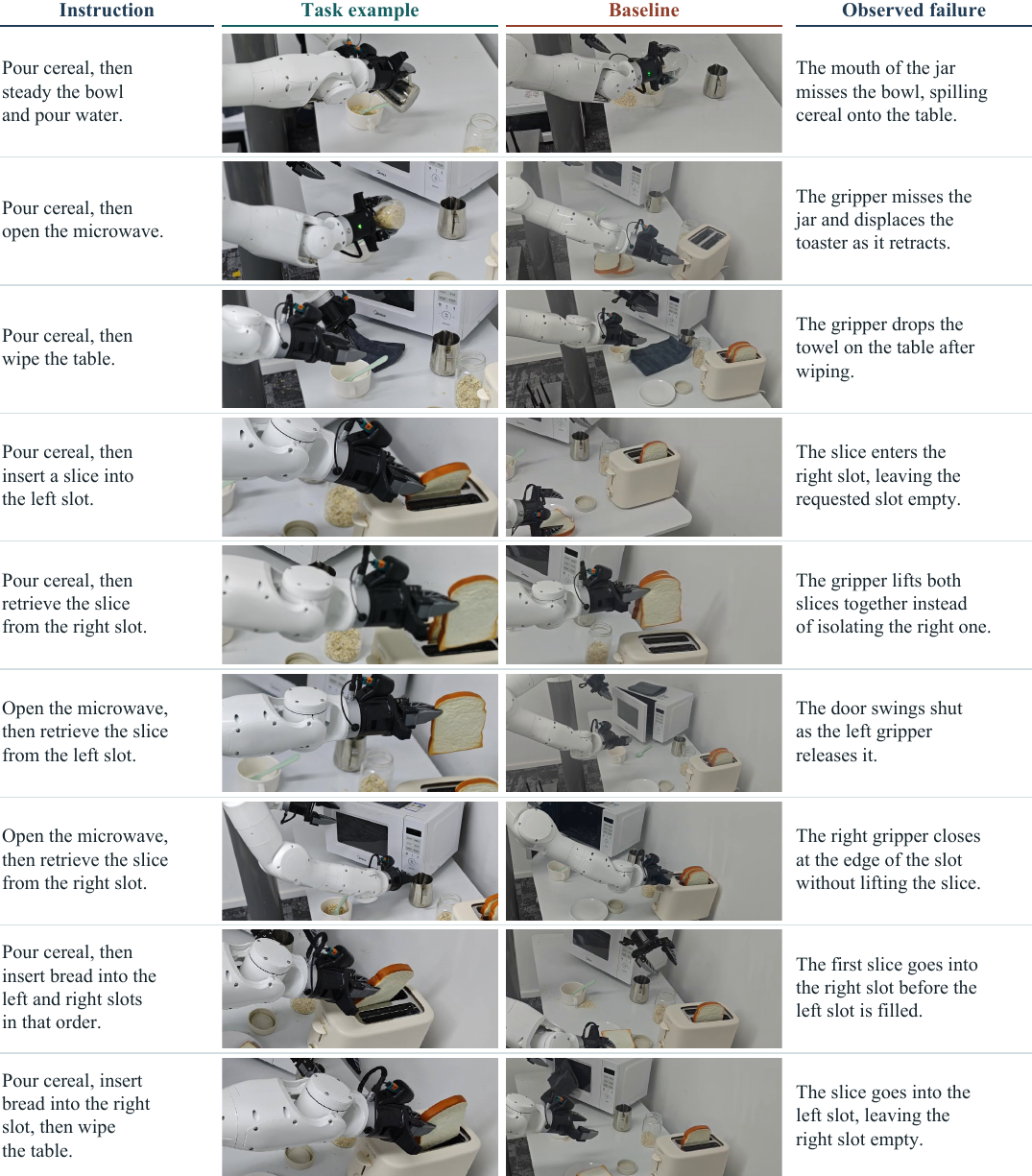}
\caption{\textbf{Physical execution across nine task compositions.} Each row pairs a BO-VLA execution with a baseline failure from a separate trial. In the side view, the farther slot is the robot's left.}
\label{fig:robot-errors}
\end{figure}

In Fig.~\ref{fig:robot-errors}, the baseline lifts both slices during retrieval in one trial and inserts a slice into the wrong slot in another. The requested slot identifies the slice to grasp during retrieval and the destination during insertion. For each operation, BO-VLA retains the same behavior and arm cues across slots, encouraging the router to reuse experts. OG-FiLM conditions the action queries on the requested slot, directing the shared grasp or placement behavior to the appropriate location.

\fi
\end{document}